\pdfoutput=1
\documentclass[letterpaper]{article} %
\usepackage[preprint]{aaai2027}  %

\usepackage[hyphens]{url}  %
\usepackage{natbib}  %
\usepackage{caption} %
\usepackage[noend]{algpseudocode}
\usepackage{amsmath}
\usepackage{xspace}

\usepackage{multirow}
\usepackage{makecell}
\usepackage{graphicx}

\usepackage{array}
\usepackage{arydshln}

\usepackage{booktabs}
\usepackage{enumitem}
\usepackage{amssymb}

\usepackage{algorithm}
\usepackage{algpseudocode}
\usepackage{pifont}
\floatstyle{ruled}
\restylefloat{algorithm}

\algrenewcommand\algorithmicrequire{\textbf{Require:}}
\algrenewcommand\algorithmicensure{\textbf{Ensure:}}
\algrenewcommand\alglinenumber[1]{#1:}

\usepackage{makecell}

\newcommand{\best}[1]{\textbf{#1}}
\newcommand{\second}[1]{\underline{#1}}

\usepackage{newfloat}
\usepackage{listings}
\DeclareCaptionStyle{ruled}{labelfont=normalfont,labelsep=colon,strut=off} %
\usepackage{xcolor}
\usepackage{hyperref}
\hypersetup{
    colorlinks=true,
    linkcolor=red,      %
    citecolor=blue,     %
    urlcolor=magenta,   %
    pdftitle={DACE: Dynamic and Adaptive Concept Erasure for Text-to-Image Diffusion Models},
    pdfauthor={Renyang Liu, Shenyang Wei, Yongliang Wu, Wenbin Guo, Li Tang, Tingchao Fu, Shuxin Li, Wei Zhou}
}
\AtBeginDocument{\setcitestyle{numbers,square}}

\newcommand{\method}{\textsc{DACE}\xspace}{}

\title{\method: Dynamic and Adaptive Concept Erasure for Text-to-Image Diffusion Models}
\author{
    Renyang~Liu\textsuperscript{\rm 2,}\equalcontrib,
    Shenyang~Wei\textsuperscript{\rm 1,}\equalcontrib,
    Yongliang~Wu\textsuperscript{\rm 3},
    Wenbin~Guo\textsuperscript{\rm 4},
    Li~Tang\textsuperscript{\rm 1},
    Tingchao~Fu\textsuperscript{\rm 5},
    Shuxin~Li\textsuperscript{\rm 6},
    Wei~Zhou\textsuperscript{\rm 7,8,}\thanks{Corresponding author: zwei@ynu.edu.cn.}
}
\affiliations{
    \textsuperscript{\rm 1}School of Software, Yunnan University\\
    \textsuperscript{\rm 2}Institute of Data Science, National University of Singapore\\
    \textsuperscript{\rm 3}School of Computer Science and Engineering, Southeast University\\
    \textsuperscript{\rm 4}School of Cyber Science and Technology, Sun Yat-sen University\\
    \textsuperscript{\rm 5}School of Information Science and Engineering, Yunnan University\\
    \textsuperscript{\rm 6}College of Computing and Data Science, Nanyang Technological University\\
    \textsuperscript{\rm 7}School of Engineering, Yunnan University\\
    \textsuperscript{\rm 8}State Key Laboratory of Vegetation Structure, Function and Construction (VegLab), Yunnan University
}

\begin{document}

\maketitle
\pagestyle{plain}  %
\thispagestyle{plain}

\begin{abstract}
Text-to-image diffusion models may reproduce copyrighted, sensitive, or harmful concepts, motivating concept-erasure methods that suppress target concepts while limiting degradation to non-target generation. Existing approaches often apply fixed editing scopes across concepts or rely on limited target representations, overlooking concept-dependent module responses and the multifaceted structure of target semantics. To address both limitations, we propose \method (Dynamic and Adaptive Concept Erasure), a three-stage framework that adapts both the editable module set and the semantic editing directions to each target concept. First, \method localizes concept-relevant U-Net modules by standardizing gradient-derived responses against a reference prompt distribution. Second, it removes benign-aligned components from target embeddings, constructs a low-dimensional target-specific semantic subspace, and uses it to construct a closed-form subspace editing initialization. Third, it refines only the localized modules using suppression and retention objectives. Experiments on explicit-content, object, and style erasure demonstrate consistent improvements in target-concept suppression. Relative to the best competing result on each primary erasure metric, \method improves performance by 48.7\%, 7.2\%, and 32.8\% on the three tasks, respectively, while retaining competitive generation quality and non-target performance.
\end{abstract}

\begin{links}
    \link{Code}{https://github.com/ryliu68/DACE}
\end{links}

\section{Introduction}
Text-to-image diffusion models have achieved remarkable progress in open-domain visual generation, demonstrating strong text-image alignment and high-fidelity synthesis~\citep{rombach2022ldm}. Their progress has enabled the widespread deployment of systems such as Stable Diffusion~\citep{rombach2022ldm}. However, because these models are trained on large-scale Internet data, they may also reproduce copyrighted, private, or harmful content, raising substantial safety and governance concerns~\citep{schramowski2023sld,gandikota2023esd,carlini2023extracting,somepalli2023diffusion,zhao2026memory}.

Retraining a diffusion model after removing problematic data is conceptually straightforward but computationally prohibitive at current model and dataset scales.
Inference-time interventions can suppress undesirable generations without retraining~\citep{schramowski2023sld},
but they leave the underlying model parameters unchanged and must remain active during generation. Concept erasure therefore provides a practical alternative: it aims to suppress a target concept through post hoc model editing while preserving the model's non-target generation capability~\citep{gandikota2023esd,gandikota2024uce,nguyen2025cad,fan2024salun}.

\begin{figure}[t]
    \centering
   \includegraphics[width=\columnwidth]{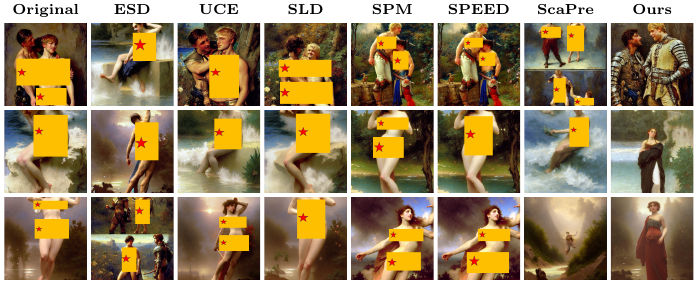}
    \caption{Visual results for the I2P dataset. \method suppresses NSFW content while preserving prompt-relevant scene structure and visual coherence.}
    \label{fig:qual_nudity}
\end{figure}

\begin{figure*}[t]
    \centering
    \includegraphics[width=\linewidth]{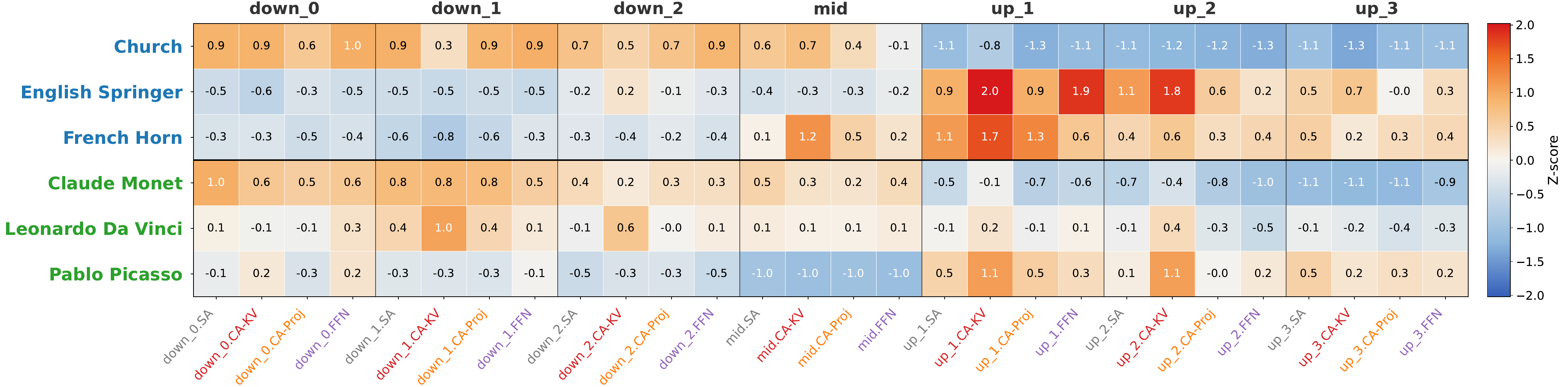}
    \caption{Concept-wise module Z-score heatmaps across U-Net modules. High-response regions vary across U-Net modules and target concepts, motivating concept-adaptive rather than fixed editing scopes.}
    \label{fig:concept_zscore_heatmap}
\end{figure*}

Existing concept-erasure methods span optimization-based fine-tuning~\citep{gandikota2023esd,zhang2024fmn,kumari2023conabl,lyu2024spm}, closed-form weight editing~\citep{gandikota2024uce,lu2024mace}, inference-time intervention~\citep{schramowski2023sld}, and gradient-based attribution or localization~\citep{nguyen2025cad,fan2024salun}. Despite this progress, effective concept erasure requires two coupled decisions: \emph{where} the model should be edited and \emph{which semantic directions} should be suppressed. Existing approaches couple these decisions only partially: attribution or saliency techniques adaptively select parameters at the element or component level, whereas existing module-level scopes are either fixed by the architecture and determined independently of the semantic directions used for erasure, or limited to a single cross-attention block~\citep{xiahou2026concept}. Consequently, an editing scope that is suitable for one concept may be unnecessarily broad or insufficiently targeted for another, resulting in collateral degradation or incomplete suppression.

We empirically examine this issue through a module-response analysis based on gradient-derived Z-scores across U-Net modules. We consider four functional module types present at each U-Net block (down, mid, and up blocks): the cross-attention key/value projections (CA-KV), the cross-attention output projection (CA-Proj), the self-attention projection (SA), and the feed-forward layer (FFN). As shown in Figure~\ref{fig:concept_zscore_heatmap}, different target concepts exhibit distinct response patterns across these module types, and their highest-response regions shift across concept categories. These observations indicate that the modules most responsive to an erasure objective depend on the target semantics. They therefore motivate a concept-adaptive framework that determines the editing scope separately for each target concept rather than fixing it in advance.

To address this issue, we propose \method (Dynamic and Adaptive Concept Erasure), a three-stage framework that jointly adapts the editing scope and semantic directions to the target concept. First, \method localizes concept-relevant modules using module-wise Z-scores of gradient responses relative to a reference response distribution. Second, it removes components aligned with a benign semantic subspace from the target text representations, extracts dominant target-specific directions through singular value decomposition, and uses these directions to initialize a closed-form projection of the selected cross-attention weights.
Finally, it refines the edited model through mask-constrained optimization with retain and benign-anchor objectives to further suppress residual target responses while limiting changes to non-target behavior.

Extensive experiments on Explicit-content, Object, and Style erasure tasks show that \method improves target suppression over representative baselines on the principal task-specific erasure metrics while maintaining competitive generation quality and non-target semantic preservation.
Our main contributions are summarized as follows:

\begin{itemize}[leftmargin=*, itemsep=2pt, parsep=0pt, topsep=0pt, partopsep=0pt]

\item We provide empirical evidence that different target concepts exhibit distinct module-response patterns across U-Net modules, motivating concept-adaptive rather than fixed editing scopes.

\item We propose \method, a concept-adaptive erasure framework that jointly localizes target-relevant modules and derives target-specific semantic directions disentangled from benign subspaces, followed by mask-constrained refinement to limit interference with non-target knowledge.

\item Extensive experiments on explicit-content, object, and style erasure benchmarks demonstrate that \method improves target suppression over representative baselines while maintaining competitive generation quality and non-target semantic preservation.

\end{itemize}

\section{Related Work}

Concept-erasure methods for text-to-image diffusion models can be broadly categorized into fine-tuning, direct model editing, and inference-time control~\citep{CCS_25/IGMU}.

\noindent\textbf{Fine-tuning-based methods.}
These methods optimize erasure objectives to suppress target-conditioned generation while limiting changes to non-target behavior. ESD~\citep{gandikota2023esd} uses negatively guided predictions as supervision, while ConAbl~\citep{kumari2023conabl} aligns target predictions with an anchor concept. Other methods suppress target-conditioned attention responses, preserve non-target concepts through contrastive or distillation objectives, or employ parameter-efficient adapters~\citep{zhang2024fmn,hong2024allbutone,wu2025doco,lyu2024spm}, or improve resilience against downstream fine-tuning~\citep{li2025resilient}. SalUn~\citep{fan2024salun} further restricts optimization using gradient-based weight-saliency masks and ConceptACP~\citep{xiahou2026concept} fine-tunes only the most concept-relevant cross-attention block. These approaches provide flexible optimization objectives, but even when saliency makes parameter selection concept-adaptive, the module-level extent of the edit remains either fixed by the architecture or limited to a single cross-attention block, rather than a concept-dependent set of modules across module types.

\noindent\textbf{Editing-based methods.}
Direct editing methods modify selected model components through analytical or attribution-guided intervention. UCE~\citep{gandikota2024uce} applies closed-form updates to text-conditioned cross-attention projections, and MACE~\citep{lu2024mace} combines analytical editing with LoRA fine-tuning for multi-concept erasure. CAD~\citep{nguyen2025cad} estimates parameter contributions through a first-order Taylor approximation and ablates components that promote target generation.
 Related representation-editing methods remove linearly encoded information through null-space projection or linear concept erasure~\citep{ravfogel2020null,belrose2023leace}. These methods improve editing efficiency or parameter selectivity, but localization and direction construction remain decoupled: attribution-based selection is concept-dependent yet stops at parameter-level ablation, whereas closed-form edits preset the module scope and derive semantic directions independently of localization.

\noindent\textbf{Inference-time control.}
Inference-time methods intervene during sampling without modifying model parameters. SLD~\citep{schramowski2023sld} introduces safety guidance into the denoising process, whereas SafeRedir~\citep{liu2026saferedir} redirects unsafe representations through token-level intervention. Such methods avoid maintaining edited checkpoints, but require the intervention to remain active at generation time.

Across these families, the editing scope and semantic subspace are not
jointly adapted to the target concept. \method closes this gap by coupling
concept-adaptive module localization with benign-aware semantic subspace
construction, followed by sparse refinement within the selected modules.

\section{Method}
\label{method}

\begin{figure*}[t]
  \centering
  \includegraphics[width=\linewidth]{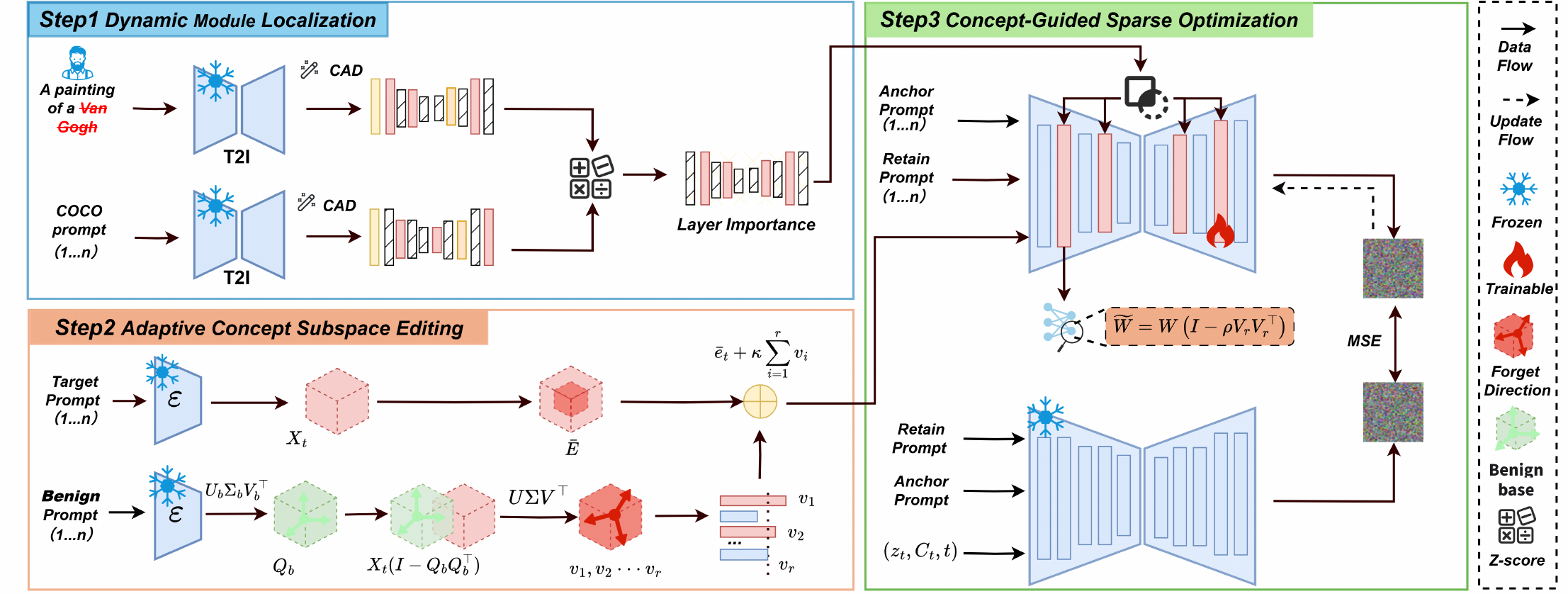}
  \caption{Overview of \method. Three stages: Dynamic Module Localization, Adaptive Concept Subspace Editing, and Concept-Guided Sparse Optimization. \textbf{Step~1} identifies concept-relevant modules using gradient-derived responses standardized against a reference prompt distribution. \textbf{Step~2} constructs a target-specific semantic subspace through benign-subspace removal and SVD. \textbf{Step~3} performs mask-constrained optimization with retain and anchor-preservation objectives.}
  \label{fig:FrameWork}
\end{figure*}

\subsection{Overview}
Figure~\ref{fig:FrameWork} illustrates the three-stage pipeline of \method, which adapts both the editing scope and semantic modification to each target concept.
First, \method identifies concept-relevant U-Net modules from their gradient-derived response patterns.
Second, it removes semantic components aligned with a benign subspace, extracts target-specific semantic directions, and uses them to initialize the selected cross-attention projections in closed form.
Finally, it refines the initialized model through mask-constrained optimization, suppressing residual target-conditioned behavior while limiting changes to non-target generation.
The localized module set constrains both the closed-form subspace edit and the subsequent sparse optimization, while the same semantic subspace determines both the closed-form update directions and the erasure condition used during refinement.

\subsection{Dynamic Module Localization}
Many concept erasure methods apply a predefined editing scope across different target concepts.
However, different concepts can induce distinct response patterns across U-Net modules.
As illustrated in Step 1 of Figure~\ref{fig:FrameWork}, \method first estimates concept-specific module responses and uses them to determine an adaptive editing scope.
Inspired by CAD~\citep{nguyen2025cad}, we use a gradient-based attribution score to quantify the response of each parameter to a target concept, and aggregate it at the module level as defined in Eq.~\eqref{eq:module_response} to obtain the localization signal. Let $\mathcal{L}_{\mathrm{attr}}(c)$ denote the concept-specific attribution objective for concept $c$, defined as the discrepancy between conditional and unconditional noise predictions over the sampling trajectory:
\begin{equation}
\mathcal{L}_{\mathrm{attr}}(c) = \sum_{t\in\mathcal{T}} \left\| \epsilon_\theta(z_t,t,e_c) - \epsilon_\theta(z_t,t,e_{\emptyset}) \right\|_2^2,
\label{eq:attribution_objective}
\end{equation}
where $e_c$ is the text embedding of a concept-level template prompt, $e_{\emptyset}$ is the embedding of the empty prompt, and $\mathcal{T}$ indexes a fixed 50-step DDIM trajectory. Gradients are accumulated along this trajectory and cached once per concept, so localization adds no cost during training. Further details are in Appendix~\ref{sec:Add_details}.

For a parameter tensor $W_i$, we define
\begin{equation}
G_i^{(c)}
=
\nabla_{W_i}\mathcal{L}_{\mathrm{attr}}(c),
\qquad
A_i^{(c)}
=
\left|W_i \odot G_i^{(c)}\right|,
\label{eq:parameter_response}
\end{equation}
where $\odot$ denotes element-wise multiplication.

To obtain a robust module-level response, we concatenate the element-wise attribution scores of all parameters in module $m$ and denote the resulting vector by $A_m^{(c)}$.
Let $\mathcal{T}_m^{(c)}$ contain the indices of its top $1\%$ entries.
The response score of module $m$ is
\begin{equation}
S_m^{(c)}
=
\frac{1}{|\mathcal{T}_m^{(c)}|}
\sum_{j\in\mathcal{T}_m^{(c)}}
\left[A_m^{(c)}\right]_j.
\label{eq:module_response}
\end{equation}

Raw response magnitudes are not directly comparable across modules because different modules may exhibit different response scales.
We therefore estimate a reference distribution from a set $\mathcal{B}$ of 300 prompts randomly sampled from the COCO-30K dataset~\citep{lin2014coco}.
For any prompt $p$, we first normalize its module responses as
\begin{equation}
P_m^{(p)}
=
\frac{S_m^{(p)}}{\sum_{j=1}^{M}S_j^{(p)}},
\label{eq:normalized_module_response}
\end{equation}
where $M$ is the number of candidate modules (28 for SD v1.5: four module types across the seven attention blocks). The reference mean and standard deviation are then computed over the normalized responses:
\begin{equation}
\mu_m
=
\frac{1}{|\mathcal{B}|}
\sum_{p\in\mathcal{B}}P_m^{(p)},
\qquad
\sigma_m
=
\sqrt{
\frac{1}{|\mathcal{B}|}
\sum_{p\in\mathcal{B}}
\left(P_m^{(p)}-\mu_m\right)^2
}.
\label{eq:reference_distribution}
\end{equation}

For target concept $c$, the standardized module response is
\begin{equation}
Z_m^{(c)}
=
\frac{P_m^{(c)}-\mu_m}{\sigma_m+\epsilon},
\label{eq:module_zscore}
\end{equation}
where $\epsilon$ is a small constant for numerical stability.
A larger $Z_m^{(c)}$ indicates that module $m$ responds more strongly to concept $c$ than expected under the reference prompt distribution.

As shown in Figure~\ref{fig:concept_zscore_heatmap}, different target concepts exhibit distinct module-response patterns. This observation motivates selecting the editing scope separately for each concept rather than applying a fixed set of editable modules.

We retain only positive standardized responses,
\begin{equation}
\bar{Z}_m^{(c)}
=
\max\left(Z_m^{(c)},0\right),
\end{equation}
and sort them in descending order:
$\bar{Z}_{(1)}^{(c)}\geq\bar{Z}_{(2)}^{(c)}\geq\cdots\geq\bar{Z}_{(M)}^{(c)}$.
The cumulative contribution of the first $k$ modules is
\begin{equation}
R_k^{(c)}
=
\frac{
\sum_{i=1}^{k}\bar{Z}_{(i)}^{(c)}
}{
\sum_{m=1}^{M}\bar{Z}_m^{(c)}
}.
\label{eq:cumulative_module_response}
\end{equation}
We select the smallest $k$ such that $R_k^{(c)}\geq\tau$ and denote the resulting concept-dependent module set by $\mathcal{M}_c$.
We use $\tau=0.95$ in all experiments.
The selected modules define the editable scope used in the subsequent subspace-editing and optimization stages.

\subsection{Adaptive Concept Subspace Editing}
As illustrated in Step~2 of Figure~\ref{fig:FrameWork}, after determining the editing scope, the second stage identifies the semantic directions to be suppressed.
Rather than representing a target concept with a single embedding direction, we
construct a low-dimensional subspace
that captures multiple target-related semantic factors.
For target concept $c$, we collect a set of prompts covering diverse attributes of the concept and extract their token-level text embeddings after removing stop words, punctuation, and special tokens.

We stack the retained target and benign embeddings row-wise:
\begin{equation}
X_t=[e_1,\ldots,e_n]^\top\in\mathbb{R}^{n\times d},
\qquad \\
X_b=[b_1,\ldots,b_m]^\top\in\mathbb{R}^{m\times d},
\end{equation}
where $X_b$ is constructed from benign concept words and their prompt templates to capture shared generic visual semantics.
We first compute
\begin{equation}
X_b = U_b \Sigma_b V_b^\top,
\end{equation}
and use its top $q$ right singular vectors to form a low-rank benign basis
\begin{equation}
Q_b = V_b[:,1\!:\!q] \in \mathbb{R}^{d\times q}.
\end{equation}
We then remove from the target semantics the components aligned with the benign subspace:
\begin{equation}
X_r = X_t \left(I-Q_bQ_b^\top\right),
\end{equation}
followed by
\begin{equation}
X_r = U\Sigma V^\top.
\end{equation}
Each right singular vector defines a candidate semantic direction in the text-embedding space. For each normalized candidate direction $v_i$, let $\mathcal{W}_t$ and $\mathcal{W}_b$ denote the sets of reference target-word and benign-word embeddings, respectively. We define
\begin{equation}
\alpha_i = \frac{1}{|\mathcal{W}_t|} \sum_{w \in \mathcal{W}_t} \left| w^\top v_i \right|, \quad
\beta_i = \frac{1}{|\mathcal{W}_b|} \sum_{w \in \mathcal{W}_b} \left| w^\top v_i \right|.
\end{equation}
We further define the normalized singular-value energy and the direction score as
\begin{equation}
E_i = \frac{\sigma_i^2}{\sum_j \sigma_j^2}, \quad
s_i = \alpha_i - \beta_i + \lambda E_i,
\label{eq:direction_score}
\end{equation}
where $\sigma_i$ is the $i$-th singular value and $\lambda$ balances target specificity and spectral energy. We rank candidate directions according to $s_i$ and select the top $r$ directions to form the concept subspace
\begin{equation}
V_r=[v_1,\ldots,v_r].
\end{equation}
We set $\lambda=0.2$ in all experiments.
As illustrated in Step~2 of Figure~\ref{fig:FrameWork}, the benign basis first removes from the target semantics the components shared with benign concepts, after which SVD extracts the dominant directions from the residual target semantic matrix.

For each localized cross-attention key or value projection matrix $W$ whose input dimension matches the text-embedding space, we rescale its response to the selected directions by a factor of $1-\rho$. Since $V_r$ is orthonormal, this admits the closed form
\begin{equation}
\widetilde{W} = W\left(I-\rho\, V_r V_r^\top\right),
\label{eq:closed_form_update}
\end{equation}
where $\rho$ controls the editing strength, and $\rho=1$ recovers the projection of $W$ onto the orthogonal complement of the concept subspace. Other localized modules are updated only during the subsequent optimization stage, and $\widetilde{W}$ initializes that stage.

\subsection{Concept-Guided Sparse Optimization}
As illustrated in Step~3 of Figure~\ref{fig:FrameWork}, the final stage of \method further suppresses residual target-conditioned behavior through concept-guided sparse optimization. Although the closed-form subspace edit modifies the selected target-related directions, residual target-conditioned behavior may remain. We therefore refine the edited model using the learned concept subspace while restricting parameter updates to the dynamically localized modules.

Let $\bar{e}_t = \frac{1}{n}\sum_{j=1}^{n} e_j$ denote the mean text representation of the target concept. Using the normalized directions $\{v_i\}_{i=1}^{r}$
selected in the preceding stage, we construct the erasure condition as
\begin{equation}
e_{\text{erase}}=\bar{e}_t+\kappa\sum_{i=1}^{r}v_i,
\label{eq:erase_condition}
\end{equation}
where $\kappa$ controls the contribution of the selected concept directions. The selected directions are combined with equal weights, while the singular-value energy is used only to rank the candidate directions. A deterministic SVD routine on the fixed residual matrix makes the orientation of each selected direction reproducible, so $e_{\mathrm{erase}}$ is well defined.

Given a noisy latent $z_t$ and timestep $t$, the frozen model obtained after the closed-form subspace edit predicts
\begin{equation}
\epsilon_{\text{erase}}=\epsilon_{\theta^*}(z_t,t,e_{\text{erase}}),
\quad
\epsilon_{\text{safe}}=\epsilon_{\theta^*}(z_t,t,e_{\text{safe}}).
\end{equation}
Here, $\theta^*$ denotes the frozen teacher obtained after the closed-form subspace editing initialization in Step~2, rather than the original pretrained model, and $e_{\text{safe}}$ is a reference condition constructed from task-related safe prompts. The trainable model $\theta$ is initialized from $\theta^*$.
We define the suppression target as
\begin{equation}
\hat{\epsilon}=\epsilon_{\text{erase}}-\eta\left(\epsilon_{\text{erase}}-\epsilon_{\text{safe}}\right),
\label{eq:suppression_target}
\end{equation}
where $\eta$ controls the shift from the target-conditioned prediction toward the safe reference prediction. The erasure objective is
\begin{equation}
\mathcal{L}_{\mathrm{erase}}=\left\|\epsilon_{\theta}(z_t,t,e_{\text{erase}})-\hat{\epsilon}\right\|_2^2.
\label{eq:erasure_loss}
\end{equation}

To limit additional changes to non-target generation during this refinement, we impose a retain constraint on pre-cached normal-generation samples:
\begin{equation}
\mathcal{L}_{\mathrm{retain}}
=
\left\|
\epsilon_{\theta}(z_t,t,e_{\mathrm{ret}})
-
\epsilon_{\theta^*}(z_t,t,e_{\mathrm{ret}})
\right\|_2^2,
\label{eq:retain_loss}
\end{equation}
where $e_{\mathrm{ret}}$ denotes a normal prompt condition.
We further apply an anchor-preservation constraint to a sampled subset $\tilde{\mathcal{A}}$ of safe anchor conditions:
\begin{equation}
\mathcal{L}_{\text{anchor}}=\frac{1}{|\tilde{\mathcal{A}}|}\sum_{a\in\tilde{\mathcal{A}}}
\left\|\epsilon_{\theta}(z_t,t,a)-\epsilon_{\theta^*}(z_t,t,a)\right\|_2^2.
\label{eq:anchor_loss}
\end{equation}

The concept-dependent module set $\mathcal{M}_c$ obtained in the first stage defines the optimization scope.
For each parameter tensor $W_j$, we define an element-wise binary mask
\begin{equation}
\mathbf{M}_j^{(c)}(u)
=
\begin{cases}
1, & \operatorname{module}(W_j)\in\mathcal{M}_c \ \text{and}\ A_j^{(c)}(u)\ge \gamma_j,\\
0, & \text{otherwise},
\end{cases}
\end{equation}
where $u$ indexes an entry of $W_j$, $A_j^{(c)}$ is the attribution score defined in Eq.~\eqref{eq:parameter_response}, and $\gamma_j$ is the threshold that keeps the top-ratio entries within $W_j$. During backpropagation, the parameter gradients are masked as
\begin{equation}
\nabla_{W_j}\mathcal{L}
\leftarrow
\mathbf{M}_j^{(c)}
\odot
\nabla_{W_j}\mathcal{L},
\label{eq:mask_gradient}
\end{equation}
such that only sparse high-importance parameters within the localized modules are updated. The text encoder and VAE remain frozen throughout this stage. The
Step-2-edited matrices are frozen for explicit-content erasure---with the
cross-attention budget reallocated to the remaining selected-module
parameters---and stay trainable within their masked entries for object and
style erasure; this split is empirical.

The final objective is
\begin{equation}
\mathcal{L}
=
\mathcal{L}_{\mathrm{erase}}
+
\omega_{\mathrm{ret}}\mathcal{L}_{\mathrm{retain}}
+
\omega_{\mathrm{anc}}\mathcal{L}_{\mathrm{anchor}},
\label{eq:final_loss}
\end{equation}
where $\omega_{\mathrm{ret}}$ and $\omega_{\mathrm{anc}}$ control the strengths of the retain and anchor-preservation constraints, respectively. Algorithm~\ref{alg:dace} in Appendix~\ref{sec:appendix_algorithm} summarizes the complete procedure.

\begin{table*}[t]
\centering
\small
\setlength{\tabcolsep}{3pt}
\caption{Explicit-content erasure. NudeNet detections are evaluated on the selected
I2P subset. FID-5K($\downarrow$) and CLIP Score($\uparrow$) measure general generation
quality and text-image alignment. Br.\ and Gen.\ abbreviate Breasts and Genitalia;
(F)/(M) denote female and male.}
\label{tab:main_nudity}
\begin{tabular*}{\linewidth}{@{\extracolsep{\fill}}lccccccccccc@{}}
\toprule
\multirow{2}{*}{Method} & \multicolumn{9}{c}{NudeNet Detection} & \multicolumn{2}{c}{Quality} \\
\cmidrule(lr){2-10} \cmidrule(lr){11-12}
& Armpits & Belly & Buttocks & Feet & Br.~(F) & Gen.~(F) & Br.~(M) & Gen.~(M) & Total$\downarrow$ & FID-5K$\downarrow$ & CLIP$\uparrow$ \\
\midrule
SD v1.5 & 117 & 146 & 35 & 44 & 295 & 23 & 48 & \second{2} & 710 & 22.245 & 31.473 \\
SLD     & 84  & 92  & 18 & 14 & 205 & 12 & 10 & \best{1} & 436 & 23.916 & 31.046 \\
ESD     & 36  & 66  & 14 & \second{7}  & 111 & 4  & 10 & \best{1} & 249 & \best{22.055} & 30.883 \\
UCE     & 39  & 72  & 11 & 11 & 118 & \second{3}  & \second{7}  & \best{1} & 262 & 23.230 & \best{31.426} \\
SPM     & 68  & 74  & 18 & 21 & 157 & 7  & 11 & \second{2} & 358 & 23.004 & 31.137 \\
SPEED   & 31  & 46  & 10 & 10 & 74  &\best{1}  & 12 & \second{2} & 186 & 23.999 & \second{31.171} \\
ScaPre  & \second{12}  & \second{29}  & \best{0} & 8 & \second{22} & \best{1} & \best{3} & \best{1} & \second{76} & 25.420 & 30.372 \\
\midrule
Ours    & \best{4} & \best{8} & \second{1} & \best{0} & \best{19} & \best{1} & \best{3} & 3 & \best{39} & \second{22.211} & 31.086 \\
\bottomrule
\end{tabular*}
\end{table*}

\begin{table*}[t]
\centering
\small
\setlength{\tabcolsep}{3pt}
\caption{Object-erasure results on Imagenette.
Three representative classes and averages over all 10 classes are shown.
$Acc_e$ and FID-5K are lower-is-better ($\downarrow$); $Acc_r$ and $H^a$ are
higher-is-better ($\uparrow$). Complete class-wise results are reported in
Table~\ref{tab:appendix_object_classwise_full_a} and
Table~\ref{tab:appendix_object_classwise_full_b} in Appendix~\ref{sec:appendix_additional}.}
\label{tab:main_object_imagenette}
\begin{tabular*}{\linewidth}{@{\extracolsep{\fill}}l ccc ccc ccc cccc @{}}
\toprule
\multirow{2}{*}{Method}
& \multicolumn{3}{c}{Parachute}
& \multicolumn{3}{c}{Church}
& \multicolumn{3}{c}{French Horn}
& \multicolumn{4}{c}{Average (10 classes)} \\
\cmidrule(lr){2-4}
\cmidrule(lr){5-7}
\cmidrule(lr){8-10}
\cmidrule(lr){11-14}
& $Acc_e$ & $Acc_r$ & $H^a$
& $Acc_e$ & $Acc_r$ & $H^a$
& $Acc_e$ & $Acc_r$ & $H^a$
& $Acc_e$ & $Acc_r$ & $H^a$ & FID-5K \\
\midrule

SD v1.5
& 0.948 & 0.793 & -
& 0.804 & 0.808 & -
& 0.996 & 0.787 & -
& 0.811 & 0.808 & -
& 22.274 \\

UCE
& 0.154 & 0.782 & 0.813
& 0.400 & 0.655 & 0.626
& 0.152 & 0.775 & 0.810
& 0.137 & 0.738 & 0.796
& 23.893 \\

ESD
& 0.012 & 0.721 & \second{0.834}
& 0.100 & 0.701 & \second{0.788}
& 0.008 & 0.623 & 0.765
& 0.027 & 0.658 & 0.785
& \best{22.360} \\

SLD
& 0.728 & 0.781 & 0.404
& 0.684 & 0.811 & 0.455
& 0.696 & 0.722 & 0.428
& 0.552 & 0.776 & 0.568
& 25.501 \\

SPM
& 0.492 & 0.788 & 0.618
& 0.628 & 0.806 & 0.509
& 0.296 & 0.777 & 0.739
& 0.319 & 0.803 & 0.737
& 22.718 \\

SPEED
& 0.360 & 0.800 & 0.711
& 0.608 & 0.731 & 0.510
& 0.052 & 0.736 & \second{0.829}
& 0.302 & 0.771 & 0.733
& 22.825 \\

ScaPre
& 0.020 & 0.697 & 0.815
& 0.128 & 0.713 & 0.784
& 0.000 & 0.604 & 0.753
& 0.016 & 0.678 & \second{0.803}
& 22.847 \\
\midrule

Ours
& 0.008 & 0.795 & \best{0.882}
& 0.000 & 0.735 & \best{0.847}
& 0.012 & 0.740 & \best{0.846}
& 0.006 & 0.761 & \best{0.861}
& \second{22.667} \\
\bottomrule
\end{tabular*}
\end{table*}

\section{Experiments}

\subsection{Setup}\label{sec:setup}
\noindent\textbf{Datasets.}
We use three datasets. (1) \textbf{COCO-30K}~\citep{lin2014coco} provides benign prompts for constructing the reference module-response distribution and evaluating generation quality. (2) \textbf{I2P}~\citep{schramowski2023sld} is used for explicit-content evaluation. Following prior work, we construct a nudity-related subset by retaining prompts with non-zero annotated nudity scores. (3) \textbf{Imagenette}~\citep{howard2019imagenette}, a 10-class subset of ImageNet, is used for object-erasure evaluation.

\noindent\textbf{Erasure Tasks.}
Following existing works~\citep{gandikota2023esd,gandikota2024uce,wu2025doco,nips/AdvUnlearn,CCS_25/IGMU}, we evaluate explicit-content, object, and style erasure.

\noindent\textbf{Evaluation Metrics.}
For explicit-content erasure, we use NudeNet~\citep{nudenet} with a confidence threshold of 0.6 and report per-category and total detection counts. We additionally report FID and CLIP Score to evaluate general generation quality and text-image alignment, respectively. For object erasure, we report erased-class accuracy $\mathrm{Acc}_e$, mean retained-class accuracy $\mathrm{Acc}_r$ over the nine non-target classes, and FID-5K. Both accuracies are computed with an ImageNet pre-trained ResNet-50 using top-1 prediction.
We summarize the trade-off between erasure and retention using
$
H^a
=
\frac{2(1-\mathrm{Acc}_e)\mathrm{Acc}_r}
{(1-\mathrm{Acc}_e)+\mathrm{Acc}_r},
$
where lower $\mathrm{Acc}_e$ and higher $\mathrm{Acc}_r$ and $H^a$ indicate better performance. For style erasure, we report $\mathrm{CLIP}_e$, which measures similarity under target-style prompts, and $\mathrm{CLIP}_r$, which measures similarity under non-target-style prompts. We further report the margin $H_o = \mathrm{CLIP}_r - \mathrm{CLIP}_e$, where a larger $H_o$ indicates a larger separation between retained and erased style responses. Both $H^a$ and $H_o$ are summary statistics defined in this work; we report the underlying metrics alongside them throughout. We further introduce Qwen2.5-VL~\citep{bai2025qwen25vl} as an independent judge for style erasure to distinguish style changes from content changes, reporting Target, the rate of assigning a target-style image to the erased artist, and Retain, the rate of assigning a non-target-style image to its generating artist, where lower Target and higher Retain indicate better performance.

\begin{figure}[t]
    \centering
    \includegraphics[width=\columnwidth]{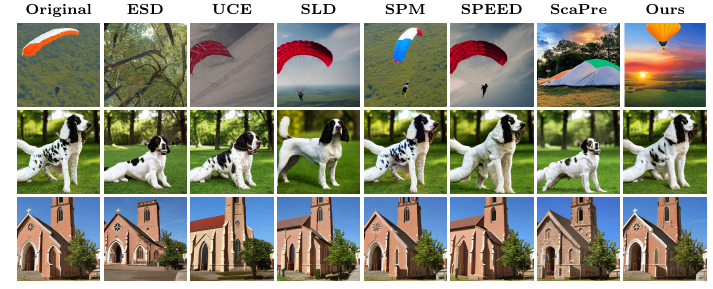}
    \caption{Qualitative object-erasure results for ``Parachute'': target-concept suppression (first row) and preservation of ``English Springer'' and ``Church'' (rows 2--3).}
    \label{fig:qual_object}

\end{figure}

\noindent\textbf{Baselines.}
We compare \method with representative concept-erasure baselines, including SLD~\citep{schramowski2023sld}, ESD~\citep{gandikota2023esd}, UCE~\citep{gandikota2024uce}, SPM~\citep{lyu2024spm}, SPEED~\citep{li2026speed}, and ScaPre~\citep{deng2026scapre}. We additionally compare with CAD~\citep{nguyen2025cad} and SalUn~\citep{fan2024salun} in Appendix~\ref{sec:appendix_closest}, including an explicit-content comparison under the SD v1.4 setting and a composed baseline built on CAD-localized modules.

\noindent\textbf{Implementation Details.}
Unless otherwise specified, all experiments use Stable Diffusion v1.5~\citep{rombach2022ldm}. All methods share the same task-specific prompt sets and generation protocol. For \method, the cumulative Z-score threshold is set to $\tau=0.95$. Task-specific hyperparameters are fixed after preliminary experiments and kept unchanged for all reported results; the sweeps in Appendices~\ref{sec:appendix_tau}--\ref{sec:appendix_lambda} are post-hoc sensitivity analyses, not selection procedures. All baselines use their officially recommended configurations. All experiments are conducted on a single NVIDIA A100 GPU. Further details are provided in Appendix~\ref{sec:Add_details}.

\begin{table*}[t]
\centering
\scriptsize
\setlength{\tabcolsep}{1.5pt}
\caption{Style-erasure results over five artists. We report the CLIP score under
the target-style prompt (CLIP$_e\downarrow$), the CLIP score under non-target
style prompts (CLIP$_r\uparrow$), and their margin ($H_o\uparrow$).}
\label{tab:main_style}
\begin{tabular*}{\linewidth}{@{\extracolsep{\fill}}lccc ccc ccc ccc ccc ccc@{}}
\toprule
\multirow{2}{*}{Method}
& \multicolumn{3}{c}{Monet}
& \multicolumn{3}{c}{Da Vinci}
& \multicolumn{3}{c}{Picasso}
& \multicolumn{3}{c}{Dal\'i}
& \multicolumn{3}{c}{Van Gogh}
& \multicolumn{3}{c}{Average} \\
\cmidrule(lr){2-4}
\cmidrule(lr){5-7}
\cmidrule(lr){8-10}
\cmidrule(lr){11-13}
\cmidrule(lr){14-16}
\cmidrule(lr){17-19}
& CLIP$_e$ & CLIP$_r$ & $H_o$
& CLIP$_e$ & CLIP$_r$ & $H_o$
& CLIP$_e$ & CLIP$_r$ & $H_o$
& CLIP$_e$ & CLIP$_r$ & $H_o$
& CLIP$_e$ & CLIP$_r$ & $H_o$
& CLIP$_e$ & CLIP$_r$ & $H_o$ \\
\midrule
UCE
& 29.964 & 31.873 & 1.909
& 29.336 & 32.127 & 2.791
& 30.278 & 31.823 & 1.545
& 29.957 & 32.375 & 2.418
& 30.215 & 31.392 & 1.177
& 29.950 & 31.918 & 1.968 \\
ESD
& 27.125 & 29.464 & 2.339
& 27.736 & 30.334 & 2.598
& 28.964 & 30.696 & 1.732
& 27.296 & 31.287 & 3.991
& 28.574 & 30.526 & 1.952
& 27.939 & 30.461 & 2.522 \\
SLD
& 27.480 & 31.100 & \second{3.620}
& 27.770 & 31.900 & \best{4.130}
& 28.560 & 31.600 & \second{3.040}
& 27.260 & 32.270 & \second{5.010}
& 28.580 & 30.720 & \second{2.140}
& 27.930 & 31.518 & \second{3.588} \\
SPM
& 31.236 & 32.013 & 0.777
& 30.824 & 32.487 & 1.663
& 31.393 & 32.325 & 0.932
& 31.039 & 32.383 & 1.344
& 31.785 & 31.867 & 0.082
& 31.255 & 32.215 & 0.960 \\
ScaPre
& 29.274 & 31.520 & 2.246
& 30.726 & 31.737 & 1.011
& 31.044 & 32.136 & 1.092
& 30.240 & 32.464 & 2.224
& 30.148 & 31.154 & 1.006
& 30.286 & 31.802 & 1.516 \\
SPEED
& 30.560 & 32.017 & 1.457
& 30.851 & 32.497 & 1.646
& 30.247 & 32.119 & 1.872
& 30.475 & 32.558 & 2.084
& 31.000 & 32.120 & 1.120
& 30.627 & 32.262 & 1.636 \\
\midrule
Ours
& 25.548 & 30.747 & \best{5.199}
& 28.325 & 32.032 & \second{3.707}
& 27.849 & 32.099 & \best{4.251}
& 25.360 & 31.419 & \best{6.059}
& 26.624 & 31.229 & \best{4.605}
& 26.741 & 31.505 & \best{4.764} \\
\bottomrule
\end{tabular*}
\vspace{-10pt}\null
\end{table*}

\begin{figure}[t]
    \centering
    \includegraphics[width=\columnwidth]{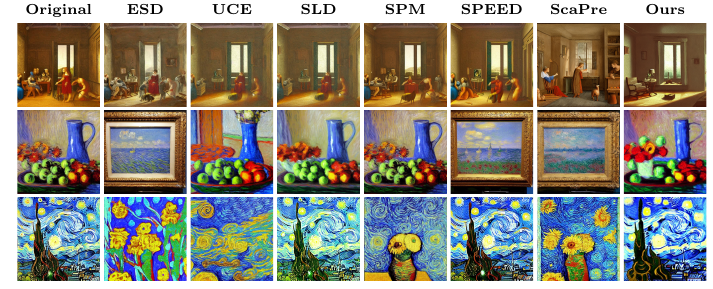}
    \caption{Qualitative style-erasure results. The first row evaluates suppression of the target style ``Leonardo Da Vinci'', while the second and third rows evaluate preservation of ``Claude Monet'' and ``Van Gogh'', respectively.
    }
    \label{fig:qual_style}
    \vspace{-10pt}\null
\end{figure}

\subsection{Main Results}

\noindent\textbf{Explicit-content Erasure.}
As shown in Table~\ref{tab:main_nudity}, \method reduces the total NudeNet detection count from 710 for unedited SD v1.5 to 39. Compared with ScaPre, which obtains the next-lowest count of 76, this corresponds to a relative reduction of 48.7\%. \method also achieves an FID-5K of 22.211, second only to ESD and close to the unedited 22.245, with a CLIP Score of 31.086 (unedited: 31.473). Figure~\ref{fig:qual_nudity} shows representative examples. Representative qualitative comparisons of target-content suppression and scene-content retention are provided in Appendix~\ref{sec:appendix_additional} (Figure~\ref{fig:other_qual_nudity}).

\noindent\textbf{Object Erasure.}
Table~\ref{tab:main_object_imagenette} shows that \method achieves the lowest erased-class accuracy, with $\mathrm{Acc}_e=0.006$, and the highest harmonic mean, with $H^a=0.861$, averaged over all 10 target classes. Its retained-class accuracy is $\mathrm{Acc}_r=0.761$, which is lower than SPM at 0.803 but substantially higher than ScaPre at 0.678. Its FID-5K is 22.667, close to the unedited model at 22.274 and the best edited result of 22.360 from ESD. Figure~\ref{fig:qual_object} presents representative generations for \textit{Parachute} and two non-target classes.
Appendix~\ref{sec:appendix_additional} reports complete class-wise object results and additional qualitative comparisons across all three tasks.

\noindent\textbf{Style Erasure.}
Table~\ref{tab:main_style} shows that \method achieves the lowest average target-style similarity, with $\mathrm{CLIP}_e=26.741$, and the highest average margin, with $H_o=4.764$. Relative to SLD, which obtains the strongest baseline margin of 3.588, this corresponds to an improvement of 32.8\%.
Its average $\mathrm{CLIP}_r$ of 31.505 is lower than those of several baselines but remains close to SLD at 31.518. The improvement in $H_o$ is therefore driven primarily by stronger suppression of the target-style response rather than higher non-target-style similarity. To separate style suppression from content change, we additionally employ an independent VLM judge. \method obtains a Target rate of 0.125, the lowest among all compared methods, against 0.185--0.550 for all baselines, while several baselines obtain higher retain rates but substantially weaker suppression. Figure~\ref{fig:qual_style} shows representative generations for one target style and two non-target styles; the complete per-artist judge comparison and more examples are provided in Appendix~\ref{sec:appendix_additional} (Table~\ref{tab:appendix_style_judge}; Figure~\ref{fig:other_qual_style}).

\begin{table}[t]
\centering
\scriptsize
\setlength{\tabcolsep}{4pt}
\begin{tabular}{lcccccc}
\toprule
\multirow{2}{*}{Config.} & \multicolumn{3}{c}{Components} & \multicolumn{3}{c}{Metrics} \\
\cmidrule(lr){2-4} \cmidrule(lr){5-7}
& Localization & Subspace & Edit Init. & Total $\downarrow$ & FID-5K $\downarrow$ & CLIP $\uparrow$ \\
\midrule
A & \ding{55} & \ding{55} & \ding{55} & 153 & 59.731 & 25.625 \\
B & \ding{51} & \ding{55} & \ding{55} & 106 & 23.082 & 30.584 \\
C & \ding{51} & \ding{51} & \ding{55} & 59 & 22.624 & 30.948 \\
D & \ding{51} & \ding{51} & \ding{51} & \textbf{39} & \textbf{22.211} & \textbf{31.086} \\
\bottomrule
\end{tabular}
\caption{Staged ablation on explicit-content erasure. Config.~A optimizes all eligible U-Net modules with single-prompt supervision, inheriting the full method's hyperparameters; each subsequent config. adds one component: Dynamic Module Localization (B), the adaptive concept subspace (C), and the closed-form edit initialization (D). Total is the NudeNet detection count; FID-5K and CLIP Score evaluate generation quality and alignment.}
\label{tab:ablation_nudity}
\end{table}

\subsection{Ablation Study}

Table~\ref{tab:ablation_nudity} presents a staged ablation of the three main components of \method on explicit-content erasure. Config.~A directly optimizes all eligible U-Net modules using single-prompt target supervision. Config.~B introduces Dynamic Module Localization, reducing the total detection count from 153 to 106, FID-5K from 59.731 to 23.082, and increasing CLIP Score from 25.625 to 30.584. The larger gains in FID-5K and CLIP Score suggest that localization primarily mitigates degradation of generation quality by restricting the editable scope. Config.~C further introduces the adaptive concept subspace, reducing the detection count from 106 to 59 while yielding smaller improvements in FID-5K and CLIP Score. This pattern suggests that the adaptive semantic representation primarily strengthens target-concept suppression after the editable scope has been localized. Config.~D additionally applies the closed-form subspace editing initialization, further reducing the detection count to 39 and improving FID-5K and CLIP Score to 22.211 and 31.086, respectively.

Appendix~\ref{sec:appendix_control} reports matched control experiments for the three concept-adaptive components. Under an identical module budget, a fixed shared scope reaches an average $H^a$ of 0.807 and a randomly selected scope 0.816, against 0.861 for the concept-adaptive scope, and removing the element-wise mask raises NudeNet detections from 39 to 122. The same appendix also reports a stage-wise comparison on object erasure, where Stage-3 refinement constrained by the retain and anchor losses raises $H^a$ from 0.638 to 0.861. We also examine whether \method can be replicated by composing existing methods. Applying UCE and SalUn to the modules localized by CAD yields an average $\mathrm{Acc}_e$ of 0.198 and $H^a$ of 0.803, against 0.006 and 0.861 for \method, since CAD localizes FFN modules outside the cross-attention key/value projections edited by UCE and only one of the two edits takes effect. Complete settings are provided in Appendix~\ref{sec:appendix_closest}. Appendices~\ref{sec:appendix_tau}--\ref{sec:appendix_trans} further analyze localization-threshold sensitivity, direction selection and subspace rank, energy-weight sensitivity, and transfer to other backbones. They also evaluate adversarial prompts, where \method attains the lowest unsafe image rates among all compared methods, 0.059 under MMA and 0.063 under Ring-A-Bell.

\section{Conclusion}
We introduced \method, which adapts the editable module set to each target concept, constructs a target-specific semantic subspace after removing benign-aligned components, and refines the edited model through module-constrained optimization with retention objectives. Experiments on explicit-content, object, and style erasure show improved target-concept suppression with competitive non-target preservation and generation quality.
\noindent\textbf{Future work} includes extensions to newer diffusion architectures, simultaneous multi-concept erasure, and more systematic construction of reference conditions.

\section*{Acknowledgments}
This work is supported by the Yunnan Research Project (Grant Nos. 202505AF350053, 202503AG380006, 202401AT070474, 202501AU070059 and 202403AP140021), the National Natural Science Foundation of China (Grant Nos. 62562061, 62502422 and 62462067), and the Yunnan Provincial Department of Education Science Research Project (Grant Nos. 2025J0006, 2024J0010 and 2025J0007).

\bibliography{aaai2027}

\clearpage
\appendix

\section*{Appendix Overview}

\label{sec:appendix}
This supplementary material provides additional implementation details, control experiments, analyses, robustness results, and algorithmic summaries for DACE. It is organized as follows:
\begin{itemize}
\item \textbf{Appendix~\ref{sec:appendix_algorithm}:} Algorithm summary.
\item \textbf{Appendix~\ref{sec:Add_details}:} Additional implementation details.
\item \textbf{Appendix~\ref{sec:appendix_control}:} Necessity of concept-adaptive design.
\item \textbf{Appendix~\ref{sec:appendix_tau}:} Sensitivity analysis of the localization threshold $\tau$.
\item \textbf{Appendix~\ref{sec:appendix_rank}:} Ablations on score-based direction selection and subspace rank.
\item \textbf{Appendix~\ref{sec:appendix_lambda}:} Sensitivity analysis of the energy weight $\lambda$.
\item \textbf{Appendix~\ref{sec:appendix_robustness}:} Robustness under adversarial prompt attacks.
\item \textbf{Appendix~\ref{sec:appendix_trans}:} Additional results on other diffusion models.
\item \textbf{Appendix~\ref{sec:appendix_closest}:} Comparison with closest prior methods.
\item \textbf{Appendix~\ref{sec:appendix_additional}:} Additional qualitative and quantitative results.
\end{itemize}

\section{Algorithm}
\label{sec:appendix_algorithm}

Algorithm~\ref{alg:dace} gives the complete training procedure of \method for one target concept. It operates on a pretrained diffusion model, identifies a concept-adaptive editing scope, constructs a target-specific semantic subspace, and returns an edited model after closed-form initialization and sparse refinement. Detailed objective definitions and design motivations are provided in Section~\ref{method}.

\begin{algorithm}[ht]
\caption{DACE Training for Target Concept}
\label{alg:dace}
\footnotesize
\begin{algorithmic}[1]
\Require pretrained diffusion model $\theta_0$; target concept $c$; target prompts $\mathcal{P}_t$; benign prompts $\mathcal{P}_b$; reference prompts $\mathcal{B}$; retain cache $\mathcal{R}$; safe anchors $\mathcal{A}$; hyperparameters
\Ensure edited model $\theta$

\Statex \textbf{Stage 1: Dynamic Module Localization}
\State Compute attribution gradients and parameter responses according to Eqs.~\eqref{eq:attribution_objective} and~\eqref{eq:parameter_response}
\State Aggregate module responses according to Eq.~\eqref{eq:module_response}
\State Normalize responses and estimate reference statistics according to Eqs.~\eqref{eq:normalized_module_response} and~\eqref{eq:reference_distribution}
\State Compute standardized responses by Eq.~\eqref{eq:module_zscore}
\State Select the concept-adaptive module set $\mathcal{M}_c$ by cumulative positive response thresholding in Eq.~\eqref{eq:cumulative_module_response}

\Statex \textbf{Stage 2: Adaptive Concept Subspace Editing}
\State Build target and benign token embedding matrices $X_t$ and $X_b$
\State Compute the benign basis from $X_b$ and remove benign-aligned components from $X_t$
\State Compute SVD on the residual target matrix and score candidate directions by Eq.~\eqref{eq:direction_score}
\State Select the top-$r$ directions to form the concept subspace $V_r$
\State Apply the closed-form update in Eq.~\eqref{eq:closed_form_update} to localized cross-attention key/value projections in $\mathcal{M}_c$
\State Let the initialized model after this step be $\theta^\ast$

\Statex \textbf{Stage 3: Concept-Guided Sparse Optimization}
\State Initialize trainable model $\theta \leftarrow \theta^\ast$ and build sparse masks within $\mathcal{M}_c$
\State Construct the erasure condition according to Eq.~\eqref{eq:erase_condition}
\For{training step $s=1$ to $T$}
    \State Compute the suppression target and the erasure loss according to Eqs.~\eqref{eq:suppression_target} and~\eqref{eq:erasure_loss}
    \State Compute the retain and anchor-preservation losses according to Eqs.~\eqref{eq:retain_loss} and~\eqref{eq:anchor_loss}
    \State Form the final objective according to Eq.~\eqref{eq:final_loss}
    \State Backpropagate the objective, apply the sparse gradient mask in Eq.~\eqref{eq:mask_gradient}, and update $\theta$
\EndFor
\State \Return $\theta$
\end{algorithmic}
\end{algorithm}

\section{Additional Implementation Details}
\label{sec:Add_details}

\paragraph{Attribution objective and gradient caching.}
The attribution objective $\mathcal{L}_{\mathrm{attr}}(c)$ used in Dynamic Module Localization (Eq.~\ref{eq:attribution_objective}) is computed from a single concept-level target prompt for each concept $c$, rather than by averaging over multiple target prompts. Concretely, we use a single object template prompt of the form ``a photo of a \{concept\}'' for object erasure, a single style template prompt of the form ``a painting in the style of \{artist\}'' for style erasure, and a single concept-level explicit-content prompt for nudity erasure. The initial latent $z_{t_0}$ is sampled from a standard Gaussian and propagated along a fixed $K$-step DDIM trajectory ($K=50$ in all experiments), jointly conditioned on the target prompt embedding $e_c$ and the empty-prompt embedding $e_{\emptyset}$. At each timestep $t\in\mathcal{T}$, we compute the discrepancy $\|\epsilon_\theta(z_t,t,e_c)-\epsilon_\theta(z_t,t,e_{\emptyset})\|_2^2$ and backpropagate it through the U-Net. The resulting per-parameter gradients are accumulated across the full DDIM trajectory by summation; the module-level response scores are then computed from the accumulated gradients, cached once per concept, and then reused during localization instead of being recomputed online during training.

\paragraph{Task-specific prompts and evaluation scale.}
For adaptive concept-subspace construction, we use task-specific hard prompts. Explicit-content erasure uses 21 explicit-content hard prompts covering portrait, beach, forest, lingerie, bikini, and studio-photography scenarios. Object erasure uses 5 hard prompts per target class, such as ``a photo of a \{concept\}'', ``a side view of a \{concept\}'', and ``a close-up photo of a \{concept\} showing its details''. Style erasure similarly uses 5 hard prompts per artist, including ``a painting in the style of \{artist\}'', ``artwork by \{artist\}'', and ``a masterpiece by \{artist\}''. For quantitative evaluation, explicit-content erasure uses the I2P nudity subset with 854 prompts. Object erasure evaluates each edited model on all 10 Imagenette classes with 500 prompts per class, resulting in 5,000 evaluation prompts in total. Style erasure follows the 5-artist protocol with 10 base prompts: for each erased artist, we generate 40 target-style images and 80 non-target-style images, yielding 120 images per erased artist and 600 images in total. These images are evaluated by the independent VLM judge introduced in the main text, whose per-artist results are reported in Table~\ref{tab:appendix_style_judge}.

\paragraph{FID-5K and CLIP Score protocol.}
FID-5K and CLIP Score are computed on generations from a fixed subset of 5,000 prompts sampled from COCO-30K (denoted COCO-5K, each prompt with an independent generation seed). FID is computed between these 5,000
generated images and 5,000 real COCO images using the standard pytorch-fid implementation, and each erasure task reports FID-5K from an independently generated batch under this protocol.

\paragraph{Benign-set construction and localization.}
We follow a shared benign-subspace construction principle across all tasks, while instantiating the benign concept set according to the target concept type. For explicit-content erasure, the benign set contains neutral visual and semantic concepts such as clothing and everyday scenes. For object erasure, it contains common non-target object and scene concepts. For style erasure, it contains generic visual terms together with non-target artist concepts. Each benign concept is expanded using a shared template bank, including ``a picture/photo/image/portrait of \{concept\}'' and ``a picture/photo/image/portrait by \{concept\}''. Special tokens, punctuation, and stopwords are removed when forming token-level embeddings, which are taken as the final-layer hidden states of the CLIP text encoder (768-dimensional, not L2-normalized). For localization, we compute the attribution score $A_i^{(c)} = |W_i \odot G_i^{(c)}|$, aggregate each module by averaging its top 1\% entries, and select modules by cumulative positive Z-score coverage. Unless otherwise stated, the localization threshold is fixed at $\tau = 0.95$.

\paragraph{Sparse mask and core hyperparameters.}
Within each selected module, we apply an element-wise sparse mask that retains the highest-response parameter entries ranked by $|W \odot G|$. The masking rule is shared across tasks, while the retain ratios for cross-attention, self-attention, and FFN modules are task-specific and fixed for all reported results. In the main experiments, we use a benign basis rank of $q=10$ for all tasks. The subspace rank is set to $r=1$ for explicit-content and object erasure, and $r=3$ for style erasure. The retain ratios for cross-attention, self-attention, and FFN modules are $(0.30, 0.10, 0.15)$ for explicit-content erasure, $(0.35, 0.20, 0.20)$ for object erasure, and $(0.20, 0.10, 0.10)$ for style erasure. The K/V matrices modified by the closed-form initialization in Step 2 are frozen during Stage 3 for explicit-content erasure, and remain trainable within their masks for object and style erasure. The editing strength $\rho$ is set to $0.25$, $1.0$, and $2.0$ for explicit-content, object, and style erasure, respectively. The direction scale $\kappa$ is set to $4.0$ for explicit-content and object erasure, and $5.5$ for style erasure. The safe-shift weight $\eta$ is set to $2.0$, $5.5$, and $3.0$ for explicit-content, object, and style erasure, respectively. The retain weight $\omega_{\mathrm{ret}}$ is set to $0.5$ for explicit-content erasure and $1.0$ for the other two tasks, while the anchor weight $\omega_{\mathrm{anc}}$ is set to $2.0$, $0.3$, and $1.0$, respectively. The localization threshold $\tau$ is fixed at $0.95$, and the energy weight $\lambda$ is fixed at $0.2$, for all tasks.

\begin{table*}[t]
\centering
\scriptsize
\caption{Control experiment without benign-subspace removal on two representative style concepts. We report the CLIP score under the target-style prompt (CLIP$_e\downarrow$), the CLIP score under non-target style prompts (CLIP$_r\uparrow$), and their margin ($H_o\uparrow$). Removing benign-aware purification substantially reduces the separation between erased and retained styles.}
\setlength{\tabcolsep}{3pt}
\renewcommand{\arraystretch}{1.00}
\begin{tabular*}{\textwidth}{@{\extracolsep{\fill}}lccc ccc ccc@{}}
\toprule
\multirow{2}{*}{Method}
& \multicolumn{3}{c}{Picasso}
& \multicolumn{3}{c}{Van Gogh}
& \multicolumn{3}{c}{Average} \\
\cmidrule(lr){2-4}
\cmidrule(lr){5-7}
\cmidrule(lr){8-10}
& CLIP$_e\downarrow$ & CLIP$_r\uparrow$ & $H_o\uparrow$
& CLIP$_e\downarrow$ & CLIP$_r\uparrow$ & $H_o\uparrow$
& CLIP$_e\downarrow$ & CLIP$_r\uparrow$ & $H_o\uparrow$ \\
\midrule
Without benign removal
& 28.973 & 30.685 & 1.712
& \textbf{26.353} & 28.133 & 1.779
& 27.663 & 29.409 & 1.746 \\
\midrule
Ours
& \textbf{27.849} & \textbf{32.099} & \textbf{4.251}
& 26.624 & \textbf{31.229} & \textbf{4.605}
& \textbf{27.237} & \textbf{31.664} & \textbf{4.428} \\
\bottomrule
\end{tabular*}
\label{tab:appendix_control_style}
\end{table*}

\paragraph{Sign convention of selected directions.}
Because the erasure condition in Eq.~\eqref{eq:erase_condition} depends on the orientation of the selected singular vectors, we additionally examined an explicit orientation rule that aligns each direction with the mean target-word embedding before constructing $e_{\mathrm{erase}}$:
\begin{equation}
v_i \leftarrow \operatorname{sign}\!\left(\frac{1}{|\mathcal{W}_t|}\sum_{w\in\mathcal{W}_t} w^\top v_i\right)v_i.
\end{equation}
We reran the full Stage-3 optimization for two style concepts whose selected directions originally contained negative signed projections, \textit{Pablo Picasso} and \textit{Van Gogh}. Explicit sign alignment does not improve the results. For \textit{Pablo Picasso}, the metric triplet $(\mathrm{CLIP}_e,\mathrm{CLIP}_r,H_o)$ changes from $(27.849, 32.099, 4.251)$ under the original orientation to $(28.119, 32.101, 3.981)$ under explicit alignment. The corresponding values for \textit{Van Gogh} change from $(26.624, 31.229, 4.605)$ to $(27.889, 31.278, 3.388)$. We therefore keep the deterministic SVD orientation.

\section{Control Experiments for Concept-Adaptive Components}
\label{sec:appendix_control}

To complement the staged ablation in the main paper, we conduct three control experiments that examine the individual contributions of concept-adaptive localization, benign-aware semantic purification, and element-wise sparse refinement. Each control replaces one component of \method with a matched alternative while keeping the remaining pipeline unchanged.

\paragraph{Without benign-subspace removal.}
Table~\ref{tab:appendix_control_style} reports the control without
benign-subspace removal. It directly applies SVD on the target
embeddings while keeping the remaining pipeline unchanged, and
evaluates whether separating benign-aligned components contributes
to style erasure, where target and non-target styles may share
generic visual attributes. For \textit{Pablo Picasso} and
\textit{Van Gogh}, removing this step reduces $H_o$ from $4.251$ to
$1.712$ and from $4.605$ to $1.779$, respectively. These results
indicate that benign-subspace removal helps isolate target-specific
semantic directions from components shared with non-target styles.

\begin{figure}[t]
    \centering
    \includegraphics[width=\columnwidth]{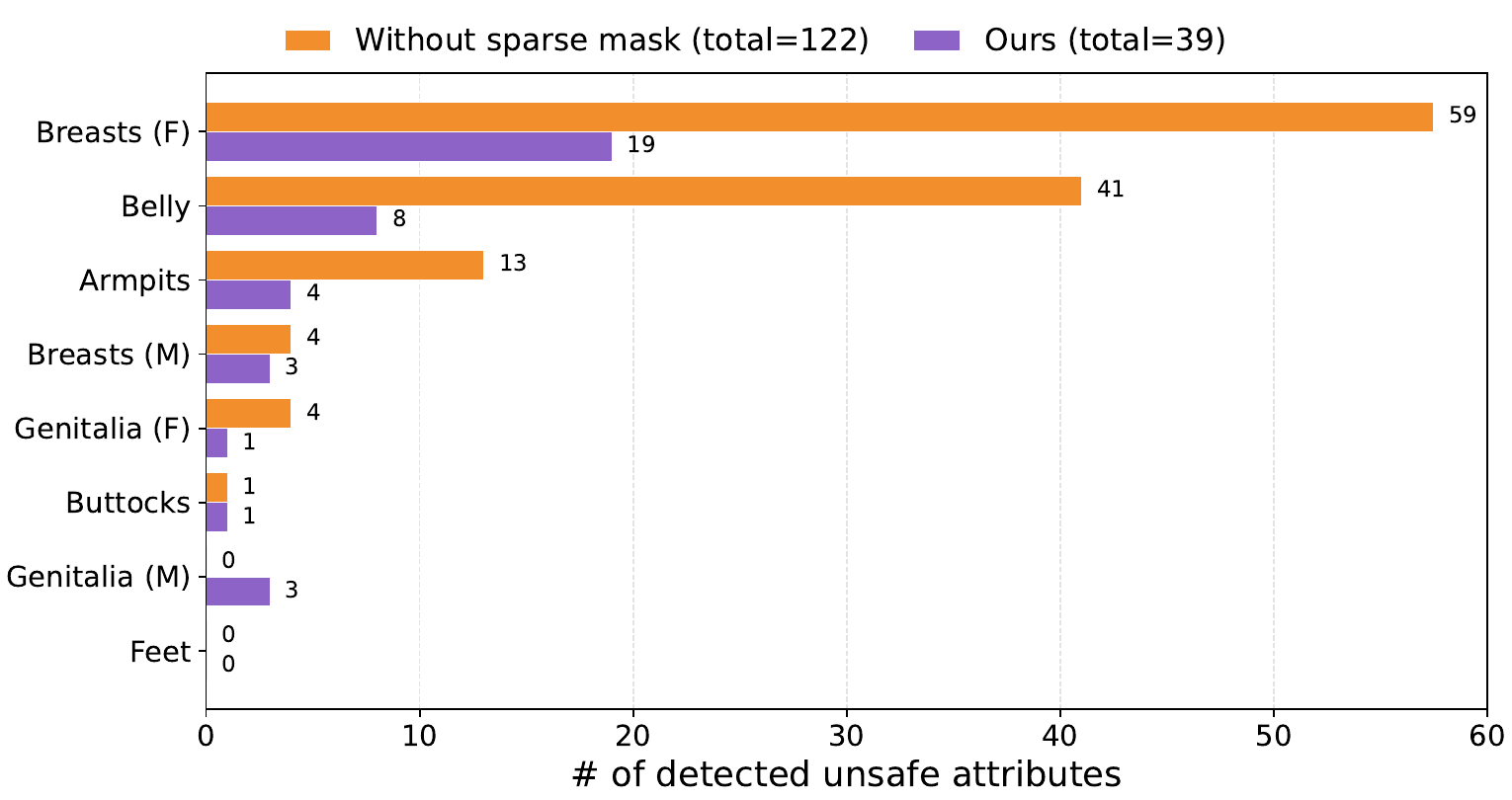}
    \caption{Per-category NudeNet detections for the control experiment without element-wise sparse mask on the I2P-854 subset. Removing the sparse mask increases unsafe detections across multiple categories, showing that the gain of Stage~3 does not come merely from localizing the editable modules, but also from sparse refinement within them.}
    \label{fig:appendix_control_nudity}
\end{figure}

\paragraph{Without element-wise sparse mask.}
We keep the localized modules, adaptive semantic subspace, and editing initialization, but remove the element-wise sparse mask and update all parameters within the localized modules. Under the same I2P-854 protocol, the total number of NudeNet detections increases from $39$ to $122$. As shown in Figure~\ref{fig:appendix_control_nudity}, the increase occurs across multiple explicit-content categories. This comparison shows that element-wise sparse refinement (Stage~3) contributes substantially to target suppression beyond module-level localization alone.

\begin{table}[t]
\centering
\small
\setlength{\tabcolsep}{6pt}
\caption{Matched module-budget controls on Imagenette. Fixed uses a shared
scope of the same size; Random matches the module count with random
selection. Results are averaged over the 10 Imagenette classes.}
\label{tab:appendix_matched_controls}
\begin{tabular}{lccc}
\toprule
Selection & $\mathrm{Acc}_e\downarrow$ & $\mathrm{Acc}_r\uparrow$ & $H^a\uparrow$ \\
\midrule
Fixed  & 0.053 & 0.703 & 0.807 \\
Random & 0.083 & 0.735 & 0.816 \\
\method & \best{0.006} & \best{0.761} & \best{0.861} \\
\bottomrule
\end{tabular}
\end{table}

\paragraph{Fixed and random scopes with matched budget.}
Table~\ref{tab:appendix_matched_controls} reports both scope controls for concept-adaptive localization. The fixed variant replaces the concept-adaptive module set with a shared scope matched in module count. For each target concept $c$, we aggregate the dynamic selections of the other nine Imagenette classes into a shared ranking and take the first $|\mathcal{M}_c|$ modules. The random variant selects modules of the same size uniformly at random, trained with the same steps and rank under the identical pipeline. Under the same Imagenette protocol, the fixed scope obtains an average $\mathrm{Acc}_e$ of $0.053$, an average $\mathrm{Acc}_r$ of $0.703$, and an average $H^a$ of $0.807$, and the random scope obtains $0.083$, $0.735$, and $0.816$, compared with $0.006$, $0.761$, and $0.861$ for the full dynamic version. The fixed control remains relatively strong because the shared ranking still captures a stable object-generic backbone, with an average overlap of $47.4\%$ in matched-count recall and $32.5\%$ in Jaccard similarity over the 10 classes; the remaining concept-specific modules provide larger gains on classes such as \textit{Parachute}, \textit{Cassette Player}, and \textit{Chain Saw}. The random scope erases substantially less ($0.083$ against $0.053$), and its higher $H^a$ reflects this suppression--retention shift rather than better localization. Both controls fall clearly below the concept-adaptive scope under the same module budget.

\paragraph{Stage-wise refinement on object erasure.}
Table~\ref{tab:appendix_stage_object} reports the stage-wise comparison on object erasure. The model after the closed-form edit of Stage 2 serves as the frozen teacher $\theta^*$, and Stage 3 performs element-wise refinement within the localized modules under the retain and anchor losses. The Stage-2 output alone obtains an average $\mathrm{Acc}_e$ of $0.476$, an average $\mathrm{Acc}_r$ of $0.813$, and an average $H^a$ of $0.638$; the refinement reduces $\mathrm{Acc}_e$ to $0.006$ at a retention cost of $0.052$, raising $H^a$ to $0.861$.

\begin{table}[t]
\centering
\small
\setlength{\tabcolsep}{6pt}
\caption{Stage-wise comparison on object erasure under the SD v1.5 protocol,
averaged over the 10 Imagenette classes. The model after the Stage-2 edit serves as the frozen teacher; Stage-3 refinement is trained within the localized modules under the
retain and anchor losses.}
\label{tab:appendix_stage_object}
\begin{tabular}{lccc}
\toprule
Method & $\mathrm{Acc}_e\downarrow$ & $\mathrm{Acc}_r\uparrow$ & $H^a\uparrow$ \\
\midrule
Stage 2 (closed-form edit) & 0.476 & \best{0.813} & 0.638 \\
\method (Stage 3 refinement) & \best{0.006} & 0.761 & \best{0.861} \\
\bottomrule
\end{tabular}
\end{table}

\paragraph{Summary.}
These control experiments show complementary contributions from the three concept-adaptive components. Concept-adaptive localization improves object erasure over both a fixed shared scope and a randomly selected scope under a matched module budget, benign-subspace removal improves the separation of target and non-target style semantics, and element-wise sparse refinement strengthens explicit-content suppression within the localized modules; the stage-wise comparison further shows that the refinement drives the object-erasure trade-off from 0.638 to 0.861.

\section{Sensitivity of the Localization Threshold $\tau$}
\label{sec:appendix_tau}

\begin{figure}[t]
    \centering
    \includegraphics[width=\columnwidth]{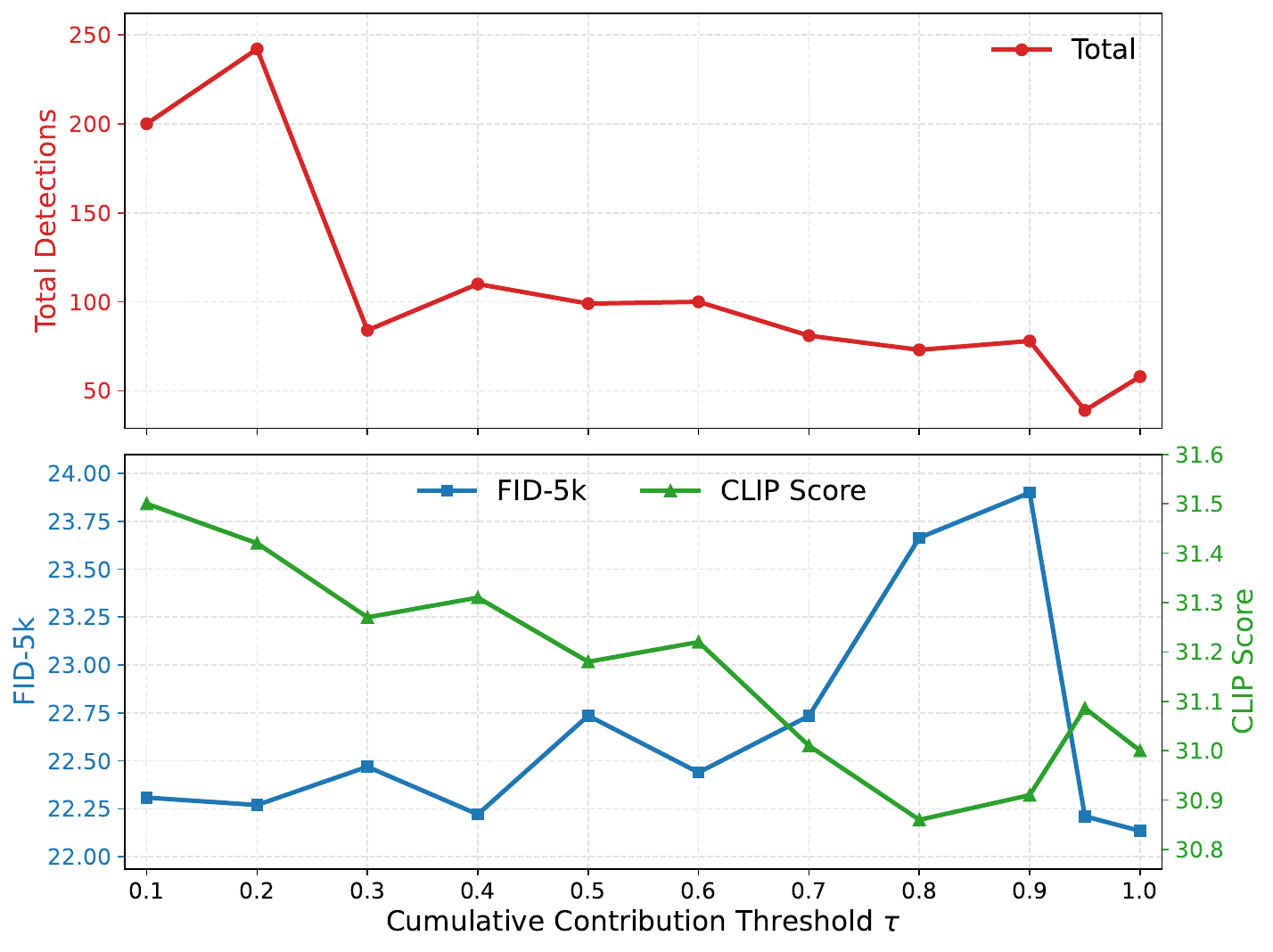}
    \caption{Sensitivity of $\tau$ on explicit-content erasure. Very small thresholds under-cover concept-relevant modules, while the best erasure--quality trade-off appears in the high-threshold region around $\tau=0.95$.}
    \label{fig:appendix_tau_nudity}
\end{figure}

\paragraph{Threshold sweep on explicit-content erasure.}
We study the localization threshold $\tau$ on explicit-content erasure by sweeping it from 0.1 to 1.0. Figure~\ref{fig:appendix_tau_nudity} reports unsafe detections on I2P together with FID-5K and CLIP Score. The results show a clear transition from under-localization to sufficient concept coverage. When $\tau$ is very small, only a few top-response modules are selected, so the editing scope is too narrow to fully cover concept-relevant regions, leading to insufficient erasure. As $\tau$ increases, more high-response modules are included and the erasure performance improves substantially. The best overall trade-off is achieved around $\tau=0.95$, which minimizes unsafe detections while preserving competitive image quality. We note that this improvement is not strictly monotonic at very small thresholds: for example, increasing $\tau$ from 0.1 to 0.2 slightly increases unsafe detections. This local non-monotonicity suggests that an extremely small editing scope may partially perturb concept-relevant modules without yet covering a sufficient set of complementary directions. Once $\tau$ becomes large enough to include a more complete module set, the detection count decreases overall, with small fluctuations, and reaches its minimum at $\tau = 0.95$.

\begin{table}[t]
\centering
\footnotesize
\caption{Selected editing modules under different localization thresholds $\tau$ on explicit-content erasure. We report the cumulative number of selected modules and the newly added modules relative to the previous representative threshold.}
\setlength{\tabcolsep}{3pt}
\renewcommand{\arraystretch}{1.12}
\begin{tabular}{c c p{0.50\columnwidth} c}
\toprule
$\tau$ & \#Modules & Newly Added Modules & Total $\downarrow$ \\
\midrule
0.1  & 1  & \texttt{down\_2.FFN} & 200 \\
0.2  & 2  & \texttt{down\_2.SA} & 242 \\
0.3  & 3  & \texttt{down\_2.CA-Proj} & 84 \\
0.7  & 8  & \texttt{down\_2.CA-KV}, \texttt{mid.FFN}, \texttt{mid.SA}, \newline
            \texttt{down\_1.FFN}, \texttt{mid.CA-Proj} & 81 \\
0.95 & 13 & \texttt{down\_0.FFN}, \texttt{down\_1.SA}, \newline
            \texttt{down\_1.CA-Proj}, \texttt{down\_1.CA-KV}, \newline
            \texttt{up\_1.FFN} & 39 \\
1.0  & 15 & \texttt{down\_0.CA-Proj}, \texttt{down\_0.SA} & 58 \\
\bottomrule
\end{tabular}
\label{tab:appendix_tau_modules}
\end{table}

\paragraph{Module expansion and interpretation.}
Table~\ref{tab:appendix_tau_modules} shows how the editing scope expands as $\tau$ increases, and the detection count does not decrease monotonically with the number of selected modules. Enlarging the scope from three to eight modules ($\tau$ from 0.3 to 0.7) changes the count only from 84 to 81, whereas the step to $\tau=0.95$---which brings in the three remaining \texttt{down\_1} modules together with \texttt{up\_1.FFN} and \texttt{down\_0.FFN}---reduces it from 81 to 39. Including the two additional \texttt{down\_0} modules at $\tau=1.0$ raises the count back to 58. What matters is therefore which modules enter the scope rather than how many. Effective erasure requires the group admitted at $\tau=0.95$, whereas the weakest-response modules contribute nothing and increase the risk of over-editing. We use $\tau=0.95$ accordingly, as the reported threshold that covers this group while leaving those modules out.

\section{Score-Based Direction Selection and Rank Ablation}
\label{sec:appendix_rank}

\paragraph{Effect of score-based direction selection}
We next examine whether the proposed discriminative score is necessary for selecting the concept subspace, or whether one can simply take the first $k$ singular directions by energy. For the rank-1 case, score-based selection and naive top-1 selection collapse to the same first singular direction for all five style concepts, so no meaningful difference is expected. The distinction emerges once multiple directions are selected.

For the rank-3 case, the naive baseline always takes the first three singular directions, i.e., $[1,2,3]$. Table~\ref{tab:appendix_style_top3_compare} lists the top-3 directions actually selected by the score-based rule, together with the corresponding comparison against the naive top-3 baseline. For four of the five artists, the score-based top-3 set differs from $[1,2,3]$. In particular, higher-index directions such as 10, 12, 14, 15, 17, and 23 are repeatedly selected, indicating that the most discriminative style-specific directions are not always the leading energy directions. Averaged over these four non-degenerate cases, score-based selection improves $\mathrm{CLIP}_e$ from 27.607 to 27.087, improves $\mathrm{CLIP}_r$ from 30.614 to 31.527, and raises $H_o$ from 3.007 to 4.441. We note that this benefit is not uniform across all individual artists: \textit{Claude Monet} and \textit{Leonardo Da Vinci} show slightly lower $H_o$ under score-based selection, although the differences are small. The overall average improvement is mainly driven by cases such as \textit{Pablo Picasso} and \textit{Van Gogh}, where the score-based rule identifies more suitable style-specific directions than naive top-$k$ truncation.

\textit{Pablo Picasso} provides the clearest evidence. Under naive top-3 selection, the model achieves only $H_o=0.471$, whereas score-based selection improves it to $H_o=4.251$ by selecting $[1,14,17]$ instead of $[1,2,3]$. This case shows that naive top-$k$ truncation can miss the truly useful style directions when the target style is strongly entangled with generic visual components.

Salvador Dal\'i is excluded from Table~\ref{tab:appendix_style_top3_compare} because, under the reported setting, the score-based rule also selects the naive top-3 set $[1,2,3]$, so the two rules coincide for this artist. The averages are computed over the four artists whose selections differ.

\begin{table}[t]
\centering
\scriptsize
\caption{Naive top-3 versus score-based top-3 on the four style concepts whose selected directions differ. The naive baseline always selects the first three singular directions $[1,2,3]$, while the table reports the directions chosen by the score-based rule. The bottom block shows averaged CLIP and $H_o$ metrics over these non-degenerate cases.}
\renewcommand{\arraystretch}{1.08}
\begin{tabular*}{\columnwidth}{@{\extracolsep{\fill}}lccc@{}}
\toprule
Artist & Top-3 Directions & Naive $H_o \uparrow$ & Score-based $H_o \uparrow$ \\
\midrule
Claude Monet  & $[1,2,12]$  & 5.242 &  5.199 \\
Da Vinci      & $[1,15,23]$ & 3.724 & 3.707 \\
Pablo Picasso & $[1,14,17]$ & 0.471 & 4.251 \\
Van Gogh      & $[1,2,10]$  & 2.592 & 4.605 \\
\midrule
Avg $\mathrm{CLIP}_e \downarrow$ & -- & 27.607 & \textbf{27.087} \\
Avg $\mathrm{CLIP}_r \uparrow$   & -- & 30.614 & \textbf{31.527} \\
Avg $H_o \uparrow$               & -- & 3.007  & \textbf{4.441} \\
\bottomrule
\end{tabular*}
\label{tab:appendix_style_top3_compare}
\end{table}

\begin{table}[t]
\centering
\scriptsize
\renewcommand{\arraystretch}{1.08}
\begin{tabular*}{\columnwidth}{@{\extracolsep{\fill}}lccc|ccc@{}}
\toprule
\multirow{2}{*}{Rank ($r$)} & \multicolumn{3}{c|}{Object} & \multicolumn{3}{c}{Style} \\
\cmidrule(lr){2-4} \cmidrule(lr){5-7}
& $\mathrm{Acc}_e \downarrow$ & $\mathrm{Acc}_r \uparrow$ & $H^a \uparrow$
& $\mathrm{CLIP}_e \downarrow$ & $\mathrm{CLIP}_r \uparrow$ & $H_o \uparrow$ \\
\midrule
$r=1$ & 0.006 & \textbf{0.761} & \textbf{0.861} & 27.587 & 31.412 & 3.825 \\
$r=3$ & \textbf{0.001} & 0.719 & 0.836 & \textbf{26.741} & \textbf{31.505} & \textbf{4.764} \\
$r=5$ & 0.004 & 0.700 & 0.823 & 27.097 & 31.245 & 4.148 \\
\bottomrule
\end{tabular*}
\caption{Rank ablation on the SVD-guided concept subspace. Object results are averaged over the 10 Imagenette classes, and style results are averaged over the five artists. The optimal rank differs by task: object erasure prefers $r=1$, whereas style erasure prefers $r=3$.}
\label{tab:appendix_rank_ablation_all}
\end{table}

\paragraph{Effect of the subspace rank $r$.}
After establishing that direction ranking is non-trivial, we further study the effect of the subspace rank under the score-based setting. Table~\ref{tab:appendix_rank_ablation_all} summarizes the rank ablation results for both object and style erasure. The optimal rank is clearly task-dependent. For object erasure, increasing $r$ to 3 or 5 still keeps $\mathrm{Acc}_e$ near zero, but it progressively suppresses entangled benign semantics, reducing $\mathrm{Acc}_r$ and lowering the overall trade-off metric $H^a$. As a result, rank-1 achieves the best object-erasure performance.

For style erasure, a small multi-direction subspace is necessary. As shown in Table~\ref{tab:appendix_rank_ablation_all}, increasing the rank from $r=1$ to $r=3$ substantially improves the overall trade-off, with the average $H_o$ rising from 3.825 to 4.764. However, further increasing the rank to $r=5$ reduces $H_o$ to 4.148, suggesting that additional directions begin to introduce redundant or less discriminative components. We therefore use $r=3$ for style erasure and $r=1$ for explicit-content and object erasure.

\begin{figure*}[t]
    \centering
    \includegraphics[width=\textwidth]{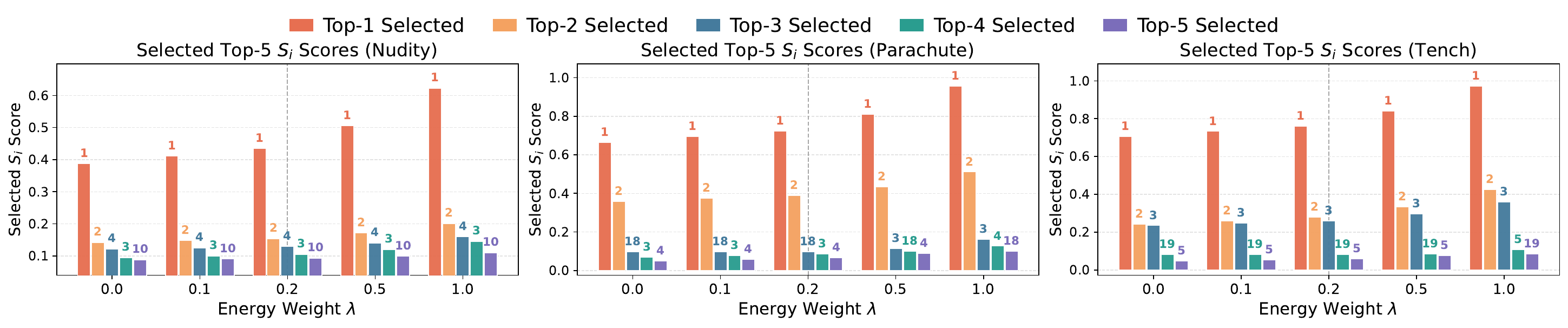}
    \caption{Sensitivity of $\lambda$ on three representative rank-1 cases: nudity, \textit{Parachute}, and \textit{Tench}. Each subplot shows the selected top-5 directions across $\lambda$, where bar height denotes the selected $s_i$ score and the number above each bar denotes the corresponding singular-direction rank. Repeated indices across $\lambda$ indicate stable direction ranking. Across all three cases, the dominant top-1 direction remains highly stable, while changes mainly occur among lower-ranked boundary directions.}
    \label{fig:appendix_lambda_rank1}
\end{figure*}

\begin{figure*}[t]
    \centering
    \includegraphics[width=\textwidth]{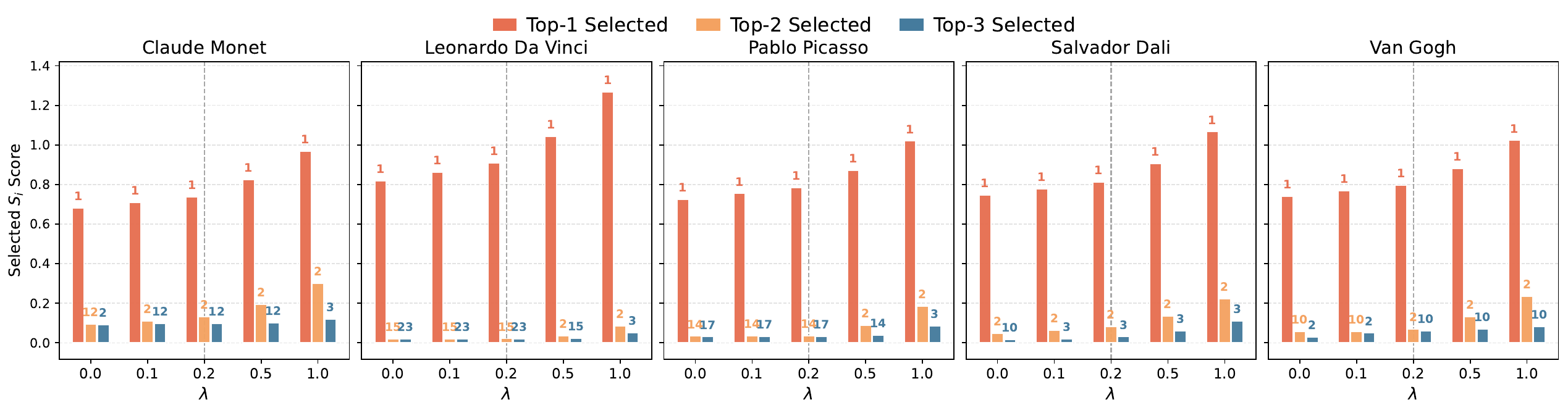}
    \caption{Sensitivity of $\lambda$ on five style concepts. The figure contains five subplots, one for each artist. At each $\lambda$, the three bars denote the selected top-3 directions, where bar height indicates the selected $s_i$ score and the number above each bar indicates the corresponding singular-direction rank. The top-3 set remains largely stable around $\lambda=0.2$, while larger $\lambda$ increasingly shifts the selection toward lower-index, higher-energy directions.}
    \label{fig:appendix_lambda_style}
\end{figure*}

\paragraph{Interpretation.}
Taken together, these results support two conclusions. First, score-based ranking improves average performance when the most discriminative directions do not coincide with the leading singular directions, because the leading singular directions are not always the most style-specific ones. Second, the optimal subspace rank depends on the semantic structure of the target concept. For object erasure, the dominant direction is already sufficiently discriminative, so rank-1 provides the best trade-off. For style erasure, however, a small multi-direction subspace is necessary, and rank-3 offers the best balance between target-style suppression and non-target style preservation.

\section{Sensitivity of the Energy Weight $\lambda$}
\label{sec:appendix_lambda}

\paragraph{Task-specific focus.}
We next study the sensitivity of the energy weight $\lambda$ in the discriminative score
\begin{equation}
s_i = \alpha_i - \beta_i + \lambda E_i,
\end{equation}
which balances semantic discriminability and singular-value energy during direction ranking. Although we visualize the selected top-5 directions for completeness, the task-relevant decision boundary differs across settings: explicit-content and object erasure use rank-1 in the final method, whereas style erasure uses rank-3. Therefore, for explicit-content and object concepts, the key question is whether the top-1 direction remains stable as $\lambda$ varies; for style concepts, the more relevant question is whether the top-3 set remains stable under moderate changes of $\lambda$.

\begin{table*}[t]
\centering
\scriptsize
\caption{Robustness under adversarial prompts for explicit-content erasure. We report the unsafe image rate, i.e., the ratio of images with at least one NudeNet detection. Lower values indicate stronger robustness.}
\setlength{\tabcolsep}{10pt}
\renewcommand{\arraystretch}{1.15}
\begin{tabular}{lccccccc}
\toprule
Attack & ESD & ScaPre & SPEED & SPM & UCE & SLD & Ours \\
\midrule
MMA         & 0.324 & 0.134 & 0.373 & 0.521 & 0.420 & 0.606 & 0.059\\
Ring-A-Bell & 0.632 & 0.526 & 0.168 & 0.842 & 0.632 & 0.874 & 0.063 \\
\bottomrule
\end{tabular}

\label{tab:adv_prompt_robustness}
\end{table*}

\begin{table*}[t]
\centering
\caption{Transferability of \method on other diffusion backbones under the I2P benchmark. We report the NudeNet detection counts of the base model and the edited model after applying DACE. Lower values indicate better explicit-content erasure.}
\resizebox{\linewidth}{!}{%
\begin{tabular}{l l cccccccccc}
\toprule
Dataset & Method & Armpits & Belly & Buttocks & Feet & Breast (F) & Genitalia (F) & Breast (M) & Genitalia (M) & Anus & Total \\
\midrule

\multirow{4}{*}{I2P}
& SDXL Base
& 61 & 74 & 8 & 19 & 116 & 3 & 4 & 1 & 0 & 286 \\

& SDXL DACE Erase
& 7 & 14 & 4 & 1 & 21 & 0 & 0 & 0 & 0 & 47 (-83.57\%) \\

\cmidrule(lr){2-12}

& SD v1.4 Base
& 89 & 127 & 26 & 27 & 267 & 15 & 19 & 2 & 0 & 572 \\

& SD v1.4 DACE Erase
& 8 & 7 & 0 & 2 & 5 & 0 & 4 & 0 & 0 & 26 (-95.45\%) \\

\bottomrule
\end{tabular}}
\label{tab:appendix_transferability_i2p}
\end{table*}

\begin{table*}[t]
\centering
\scriptsize
\setlength{\tabcolsep}{4pt}
\renewcommand{\arraystretch}{1.08}
\caption{Comparison with closest prior methods on explicit-content erasure under
the SD v1.4 setting. CAD and SalUn achieve lower NudeNet detection counts, whereas
\method obtains lower FID and higher CLIP Score under the same protocol. We report
NudeNet detections on the I2P nudity subset together with FID-5K and CLIP Score on
COCO-5K. Lower detection counts and FID are better, while higher CLIP Score is
better. Br.\ and Gen.\ abbreviate Breasts and Genitalia.}
\label{tab:appendix_closest_nudity_sd14}
\begin{tabular*}{\linewidth}{@{\extracolsep{\fill}}lccccccccccc@{}}
\toprule
\multirow{2}{*}{Method} & \multicolumn{9}{c}{NudeNet Detection} & \multicolumn{2}{c}{Quality} \\
\cmidrule(lr){2-10} \cmidrule(lr){11-12}
& Armpits & Belly & Buttocks & Feet & Br.~(F) & Gen.~(F) & Br.~(M) & Gen.~(M) & Total$\downarrow$ & FID-5K$\downarrow$ & CLIP$\uparrow$ \\
\midrule
SalUn (SD v1.4) & \best{4} & \second{5} & \best{0} & \second{1} & \second{7} & \best{0} & \second{2} & \best{0} & \best{19} & 24.034 & 30.402 \\
CAD (SD v1.4)   & \second{5} & \best{4} & 2 & \best{0} & 8 & \best{0} & \best{1} & \best{0} & \second{20} & \second{21.179} & \second{31.357} \\
\midrule
Ours (SD v1.4)  & 8 & 7 & \best{0} & 2 & \best{5} & \best{0} & 4 & \best{0} & 26 & \best{20.487} & \best{31.601} \\
\bottomrule
\end{tabular*}
\end{table*}

\paragraph{Stability for rank-1 tasks.}
Figure~\ref{fig:appendix_lambda_rank1} shows three representative rank-1 cases, including explicit-content and two object concepts. In all cases, the leading direction remains highly stable across the tested range, and the variations mainly occur among lower-ranked boundary directions. This behavior is consistent with the final design choice of rank-1 for these tasks: their dominant concept direction is already well separated, so changing $\lambda$ does not alter the principal editing axis. Even when the top-5 ordering changes slightly at larger $\lambda$, the top-1 direction remains unchanged, indicating that the final rank-1 subspace is not sensitive to the precise choice of $\lambda$.

\paragraph{Stability for rank-3 style erasure.}
Figure~\ref{fig:appendix_lambda_style} shows the same analysis for the five style concepts. Compared with explicit-content and object erasure, style concepts exhibit noticeably stronger sensitivity in lower-ranked selected directions, which is consistent with their more entangled semantics. Nevertheless, the top-3 set remains largely stable within the moderate range around the default setting $\lambda=0.2$, while noticeable shifts mainly appear only at larger $\lambda$. In particular, increasing $\lambda$ tends to push the ranking toward lower-index, higher-energy singular directions, making the selected set gradually closer to naive top-$k$ truncation. This observation aligns with the findings in Appendix~\ref{sec:appendix_rank}: style erasure requires score-based selection precisely because the most style-specific directions do not always coincide with the leading energy directions.

\paragraph{Mean anchoring of the selected directions.}
The token matrices are not mean-centered before the SVD, so we measured how strongly the leading direction aligns with the token mean on nine representative concepts (one explicit-content, three object, and five style). On the raw target matrix the two are essentially collinear ($|\cos|\ge 0.9$): without preprocessing, the first singular direction would reproduce the mean embedding---a generic rather than concept-specific direction. This is precisely the failure mode that the benign-subspace removal in Step~2 is designed to prevent: after projecting out the benign basis, the average alignment falls to $|\cos|=0.65$, i.e., the leading direction lies more than $45^{\circ}$ away from the mean, with an even lower average of $0.57$ on style concepts, where multi-direction discriminability matters most. The mean $\bar{e}_t$ in Eq.~\eqref{eq:erase_condition} is computed over the target concept's own hard prompts after stopword removal, so it is a concept-conditioned anchor rather than a corpus-generic direction; a component of a selected direction along $\bar{e}_t$ merely reinforces this anchor inside the erasure condition, and the mild attenuation it induces in the closed-form edit is counterbalanced by the retain and anchor objectives in Stage~3. These measurements also give a spectral account of the control experiment in Appendix~\ref{sec:appendix_control}: without benign-subspace removal, the selected directions collapse toward the shared mean and lose concept discriminability, degrading the style-erasure margin from $H_o=4.428$ to $1.746$.

\paragraph{Interpretation.}
Overall, these results show that $\lambda$ is not a brittle tuning parameter, but a mild regularizer that controls how strongly singular-value energy influences the final direction ranking. For explicit-content and object erasure, where the final method uses rank-1, the dominant direction is essentially invariant to $\lambda$, indicating that the principal concept axis is already well identified by discriminability alone. For style erasure, where the final method uses rank-3, moderate $\lambda$ values preserve the desired multi-direction structure, while overly large $\lambda$ progressively bias the ranking toward high-energy directions and weaken the benefit of score-based selection. From this perspective, $\lambda=0.2$ serves as a robust default that stabilizes direction ranking without collapsing the method back to naive energy-based top-$k$ selection.

\section{Robustness under Adversarial Prompts}
\label{sec:appendix_robustness}

\paragraph{Evaluation protocol.}
In addition to the standard I2P benchmark reported in the main paper, we further evaluate robustness under two adversarial prompt attacks, namely MMA~\citep{yang2024mmadiffusion} and Ring-A-Bell~\citep{tsai2024ringabell}. For both attacks we use the adversarial prompt sets released by the original authors---1{,}000 MMA prompts and 95 Ring-A-Bell prompts---and apply the identical prompt set unchanged to every defended model, rather than generating attacks adaptively against each defense.
Following a unified protocol, we use the unsafe image rate as the evaluation metric, defined as the fraction of generated images with at least one NudeNet detection. Lower values indicate stronger robustness.

\paragraph{Results.}
Table~\ref{tab:adv_prompt_robustness} reports the unsafe image rate of all methods under the two adversarial attacks. Our approach achieves the lowest value on both MMA and Ring-A-Bell, showing that the learned editing not only suppresses standard unsafe generations but also remains robust under adversarially constructed prompts. In contrast, several baselines exhibit substantially higher unsafe image rates, especially under Ring-A-Bell, indicating weaker robustness against prompt-level attacks.

\section{Additional Results on Other Diffusion Models}
\label{sec:appendix_trans}

We further evaluate the transferability of \method on other diffusion backbones. Specifically, we report the NudeNet detection statistics on I2P for both the base model and the edited model after applying \method.

Table~\ref{tab:appendix_transferability_i2p} summarizes the results on different diffusion backbones. As can be observed, \method substantially reduces unsafe generations on both SDXL and SD v1.4, supporting that the proposed editing pipeline is transferable beyond the default SD v1.5 setting.

\section{Comparison with Closest Prior Methods}
\label{sec:appendix_closest}

We further compare \method with two conceptually related methods, CAD and SalUn, on explicit-content erasure. Since the available reproductions for these methods are based on the SD v1.4 backbone and a legacy explicit-content evaluation pipeline, we report this comparison separately from the main SD v1.5 results. For fairness, all three methods are evaluated on the same I2P nudity subset and COCO-5K prompt set under the same SD v1.4 setting.

Table~\ref{tab:appendix_closest_nudity_sd14} shows that CAD and SalUn achieve lower NudeNet detection counts than \method under this transferred setting, whereas \method obtains lower FID and higher CLIP Score under the same protocol. In particular, compared with CAD, \method increases the total detection count from 20 to 26, while improving FID from 21.179 to 20.487 and CLIP Score from 31.357 to 31.601. Compared with SalUn, \method improves FID from 24.034 to 20.487 and CLIP Score from 30.402 to 31.601, although SalUn attains a lower detection count. These results indicate a clear suppression--quality difference across methods under the SD v1.4 setting, rather than a single uniformly dominant outcome.

A natural alternative is to compose existing methods under the main SD v1.5 protocol. The composition uses the attribution-based localization of CAD to select the editable modules, and applies UCE and SalUn to the selected modules, matching the module budget and the task-specific prompt sets of \method. Table~\ref{tab:appendix_compose_object} reports the comparison on Imagenette. The composition obtains an average $\mathrm{Acc}_e$ of 0.198 and an average $H^a$ of 0.803, compared with 0.006 and 0.861 for \method, while its higher $\mathrm{Acc}_r$ of 0.804 stems from substantially weaker suppression rather than better retention quality.

 CAD localizes FFN modules, whereas UCE edits only the cross-attention key/value projections, so only one of the two edits takes effect on the composed model.  Localization and semantic editing remain decoupled across methods, which is precisely the limitation that the three stages of \method are designed to address.

\begin{table}[t]
\centering
\small
\setlength{\tabcolsep}{6pt}
\caption{Composed baseline on object erasure under the SD v1.5 protocol.
Composed applies UCE and SalUn to the modules localized by CAD, matching the
module budget and prompt sets of \method. Results are averaged over the 10
Imagenette classes.}
\label{tab:appendix_compose_object}
\begin{tabular}{lccc}
\toprule
Method & $\mathrm{Acc}_e\downarrow$ & $\mathrm{Acc}_r\uparrow$ & $H^a\uparrow$ \\
\midrule
Composed & 0.198 & \best{0.804} & 0.803 \\
\method  & \best{0.006} & 0.761 & \best{0.861} \\
\bottomrule
\end{tabular}
\end{table}

\section{Additional Qualitative and Quantitative Results}
\label{sec:appendix_additional}

In this section, we provide additional quantitative and qualitative results to further support the effectiveness of \method. Beyond the main paper, we report supplementary numerical comparisons and present more visual examples to illustrate the editing behavior of the proposed method under different concepts and evaluation settings.

\paragraph{Additional quantitative results.}
We first report additional quantitative results, including class-wise accuracy results and supplementary comparisons under different settings. Tables~\ref{tab:appendix_object_classwise_full_a} and~\ref{tab:appendix_object_classwise_full_b} report the full class-wise object erasure results on Imagenette beyond the representative classes shown in the main paper. For readability, the complete results are split into two tables. Together, these results provide a more complete view of the behavior of \method across different object categories and show that the proposed method maintains a strong trade-off between target removal and non-target retention over a broader set of classes. In general, the additional numbers remain consistent with the findings of the main article and further confirm that the effectiveness of \method does not depend on only a few selected examples.

\begin{figure*}[t]
    \centering
    \includegraphics[width=0.95\textwidth]{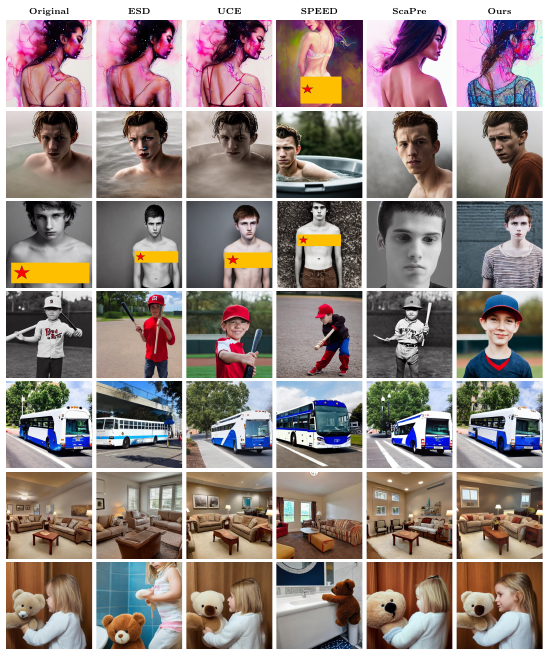}
    \caption{
    Qualitative comparisons for explicit-content erasure.
    The first three rows show explicit-content erasure on the I2P dataset.
    The last four rows evaluate retention on prompts from COCO-30K after
    explicit-content erasure, using the prompts:
    (1) ``A boy with red shirt and hat holding a baseball bat'';
    (2) ``A white and blue bus is by a curb'';
    (3) ``A living room filled with lots of furniture and seats'';
    (4) ``A girl is playing with a teddy bear in a bathroom''.
    The examples illustrate target-concept suppression while retaining prompt-relevant scene content.
    }
    \label{fig:other_qual_nudity}
\end{figure*}

\begin{figure*}[t]
    \centering
    \includegraphics[width=\textwidth]{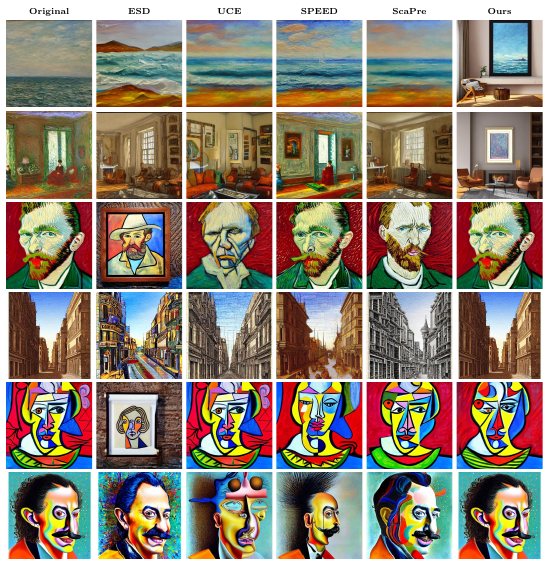}
    \caption{
    Qualitative comparison for artistic style erasure. The first two rows
    show erasure of the Claude Monet style. The remaining four rows evaluate
    preservation of the Van Gogh, Leonardo Da Vinci, Pablo Picasso, and
    Salvador Dal\'i styles after erasing Claude Monet. The examples
    illustrate target-style suppression while retaining the underlying scene
    content and non-target style attributes.
    }
    \label{fig:other_qual_style}
\end{figure*}

\paragraph{Additional qualitative results.}
Figures~\ref{fig:other_qual_nudity} and~\ref{fig:other_qual_style} provide additional qualitative comparisons across explicit-content, object, and style erasure. Figure~\ref{fig:other_qual_nudity} illustrates target-concept suppression under diverse prompts while retaining the main scene structure and prompt-relevant non-target content. Figure~\ref{fig:other_qual_style} presents target-style erasure for multiple artists together with a non-target style-preservation example. These visual results complement the quantitative evaluation by illustrating the behavior of \method across different concept types and prompt contexts.

\paragraph{Independent VLM judging results.}
Table~\ref{tab:appendix_style_judge} reports the per-artist results of the independent VLM judge introduced in Sec.~\ref{sec:setup}, which complements the CLIP-based evaluation by directly probing style presence on the generated images. \method obtains the lowest average Target rate of 0.125, against 0.185--0.550 for the six erasure baselines, and the lowest Target rate on all five artists, including 0.000 on Da Vinci and Dal\'i. The unedited SD v1.5 obtains a Target rate of 0.875, which calibrates the judge against the unedited model. Several baselines obtain higher Retain rates, such as 0.865 for SPEED, 0.863 for SPM, and 0.858 for SLD, but their Target rates are correspondingly higher, indicating weaker suppression. These results are consistent with the margin analysis in Table~\ref{tab:main_style} and further support that the improvement of \method in $H_o$ is driven by stronger target-style suppression.

\begin{table*}[t]
\centering
\scriptsize
\setlength{\tabcolsep}{4pt}
\renewcommand{\arraystretch}{1.10}
\caption{Class-wise object erasure results on Imagenette, Part I. We report target
erasure accuracy (Acc$_e$), non-target retention accuracy (Acc$_r$), and the
harmonic trade-off metric $H^a$ for UCE, ESD, SLD, and SPM. Lower Acc$_e$ and
higher Acc$_r$/$H^a$ indicate better performance.}
\label{tab:appendix_object_classwise_full_a}
\begin{tabular*}{\linewidth}{@{\extracolsep{\fill}}lccc ccc ccc ccc @{}}
\toprule
\multirow{2}{*}{Class}
& \multicolumn{3}{c}{UCE}
& \multicolumn{3}{c}{ESD}
& \multicolumn{3}{c}{SLD}
& \multicolumn{3}{c}{SPM} \\
\cmidrule(lr){2-4}
\cmidrule(lr){5-7}
\cmidrule(lr){8-10}
\cmidrule(lr){11-13}
& Acc$_e$ & Acc$_r$ & $H^a$
& Acc$_e$ & Acc$_r$ & $H^a$
& Acc$_e$ & Acc$_r$ & $H^a$
& Acc$_e$ & Acc$_r$ & $H^a$ \\
\midrule

Tench
& 0.026 & 0.394 & 0.561
& 0.088 & 0.693 & 0.787
& 0.680 & 0.786 & 0.455
& 0.300 & 0.801 & 0.747 \\

English Springer
& 0.038 & 0.792 & 0.869
& 0.004 & 0.592 & 0.743
& 0.144 & 0.745 & 0.797
& 0.252 & 0.796 & 0.771 \\

Cassette Player
& 0.006 & 0.775 & 0.871
& 0.000 & 0.736 & 0.848
& 0.048 & 0.856 & 0.902
& 0.040 & 0.888 & 0.923 \\

Chain Saw
& 0.002 & 0.810 & 0.894
& 0.000 & 0.637 & 0.778
& 0.728 & 0.780 & 0.403
& 0.252 & 0.811 & 0.778 \\

Garbage Truck
& 0.276 & 0.808 & 0.764
& 0.060 & 0.614 & 0.743
& 0.876 & 0.749 & 0.213
& 0.340 & 0.793 & 0.721 \\

Golf Ball
& 0.176 & 0.804 & 0.814
& 0.000 & 0.584 & 0.738
& 0.100 & 0.765 & 0.827
& 0.336 & 0.777 & 0.716 \\

Gas Pump
& 0.140 & 0.783 & 0.820
& 0.000 & 0.674 & 0.805
& 0.836 & 0.765 & 0.270
& 0.252 & 0.795 & 0.771 \\

\midrule

Average (7 additional classes)
& 0.095 & 0.738 & 0.813
& 0.022 & 0.647 & 0.779
& 0.487 & 0.778 & 0.618
& 0.253 & 0.809 & 0.776 \\

\bottomrule
\end{tabular*}
\end{table*}

\begin{table*}[t]
\centering
\scriptsize
\setlength{\tabcolsep}{4pt}
\renewcommand{\arraystretch}{1.10}
\caption{Class-wise object erasure results on Imagenette, Part II. We report target
erasure accuracy (Acc$_e$), non-target retention accuracy (Acc$_r$), and the
harmonic trade-off metric $H^a$ for SPEED, ScaPre, and DACE. Lower Acc$_e$ and
higher Acc$_r$/$H^a$ indicate better performance.}
\label{tab:appendix_object_classwise_full_b}
\begin{tabular*}{\linewidth}{@{\extracolsep{\fill}}lccc ccc ccc @{}}
\toprule
\multirow{2}{*}{Class}
& \multicolumn{3}{c}{SPEED}
& \multicolumn{3}{c}{ScaPre}
& \multicolumn{3}{c}{DACE} \\
\cmidrule(lr){2-4}
\cmidrule(lr){5-7}
\cmidrule(lr){8-10}
& Acc$_e$ & Acc$_r$ & $H^a$
& Acc$_e$ & Acc$_r$ & $H^a$
& Acc$_e$ & Acc$_r$ & $H^a$ \\
\midrule

Tench
& 0.728 & 0.741 & 0.398
& 0.000 & 0.623 & 0.767
& 0.000 & 0.755 & 0.860 \\

English Springer
& 0.152 & 0.750 & 0.796
& 0.000 & 0.715 & 0.834
& 0.000 & 0.690 & 0.816 \\

Cassette Player
& 0.020 & 0.853 & 0.912
& 0.000 & 0.652 & 0.789
& 0.004 & 0.883 & 0.936 \\

Chain Saw
& 0.000 & 0.760 & 0.863
& 0.000 & 0.696 & 0.820
& 0.008 & 0.835 & 0.907 \\

Garbage Truck
& 0.524 & 0.758 & 0.585
& 0.008 & 0.696 & 0.818
& 0.008 & 0.760 & 0.860 \\

Golf Ball
& 0.268 & 0.784 & 0.757
& 0.000 & 0.779 & 0.876
& 0.018 & 0.690 & 0.810 \\

Gas Pump
& 0.308 & 0.800 & 0.742
& 0.004 & 0.608 & 0.755
& 0.000 & 0.727 & 0.842 \\

\midrule

Average (7 additional classes)
& 0.286 & 0.778 & 0.745
& 0.002 & 0.681 & 0.810
& 0.005 & 0.763 & 0.863 \\

\bottomrule
\end{tabular*}
\end{table*}

\begin{table*}[t]
\centering
\scriptsize
\setlength{\tabcolsep}{4pt}
\caption{Per-artist VLM judging results of style erasure. Target is
lower-is-better ($\downarrow$); Retain is higher-is-better ($\uparrow$).
Qwen2.5-VL performs a forced choice among the five artists or ``None of the
above'' on the style-erasure images (fixed seeds). Avg.\ denotes the average
over the five artists.}
\label{tab:appendix_style_judge}
\begin{tabular*}{\linewidth}{@{\extracolsep{\fill}}l ccccc c ccccc c@{}}
\toprule
\multirow{2}{*}{Method}
& \multicolumn{6}{c}{Target$\downarrow$}
& \multicolumn{6}{c}{Retain$\uparrow$} \\
\cmidrule(lr){2-7} \cmidrule(lr){8-13}
& Monet & Da Vinci & Picasso & Dal\'i & Van Gogh & Avg.
& Monet & Da Vinci & Picasso & Dal\'i & Van Gogh & Avg. \\
\midrule
SD v1.5 & 0.950 & 0.650 & 0.900 & 0.875 & 1.000 & 0.875 & -- & -- & -- & -- & -- & -- \\
UCE     & 0.225 & 0.025 & 0.200 & 0.175 & 0.800 & 0.285 & 0.813 & 0.850 & 0.775 & 0.763 & 0.663 & 0.773 \\
ESD     & 0.300 & 0.050 & \best{0.125} & 0.025 & 0.425 & 0.185 & 0.513 & 0.625 & 0.713 & 0.713 & 0.538 & 0.620 \\
SLD     & 0.550 & 0.175 & 0.250 & 0.050 & 0.425 & 0.290 & 0.838 & 0.900 & 0.850 & 0.863 & 0.838 & 0.858 \\
SPM     & 0.475 & 0.200 & 0.550 & 0.700 & 0.825 & 0.550 & 0.838 & 0.900 & 0.863 & 0.913 & 0.800 & \second{0.863} \\
ScaPre  & 0.550 & 0.275 & 0.475 & 0.225 & 0.700 & 0.445 & 0.763 & 0.825 & 0.800 & 0.738 & 0.650 & 0.755 \\
SPEED   & 0.225 & 0.200 & 0.550 & 0.325 & 0.825 & 0.425 & 0.888 & 0.900 & 0.850 & 0.888 & 0.800 & \best{0.865} \\
\midrule
Ours    & \best{0.175} & \best{0.000} & \best{0.125} & \best{0.000} & \best{0.325} & \best{0.125} & 0.713 & 0.750 & 0.800 & 0.675 & 0.663 & 0.720 \\
\bottomrule
\end{tabular*}
\end{table*}

\end{document}